\documentclass[10pt,twocolumn,letterpaper]{article}

\usepackage[pagenumbers]{cvpr} 

\usepackage{algorithm}
\usepackage{algpseudocode}

\newcommand{\sceneid}[1]{{\scriptsize\texttt{#1}}}

\definecolor{cvprblue}{rgb}{0.21,0.49,0.74}
\usepackage[pagebackref,breaklinks,colorlinks,allcolors=cvprblue]{hyperref}

\def\confName{CVPR}
\def\confYear{2027}

\title{CoFields: Learning Continuous Co-Membership Fields for 3D Instance Segmentation}

\author{
    Hongjung Lee$^{\star\circ}$ \quad
    Jaewon Lee$^{\star\circ}$ \quad
    Jinah Kim$^{\circ}$ \quad
    Jihong Park$^{\diamond\circ}$ \quad
    Hyejun Yoon$^{\circ}$\\
    Hanbin Jang$^{\circ}$ \quad
    Jungmin Yoo$^{\diamond\circ}$ \quad
    Jeongwoo Oh$^{\star\circ}$ \quad
    Songhwai Oh$^{\star\circ}$\\[4pt]
    {\small
    $^{\star}$Seoul National University \quad
    $^{\diamond}$Hanyang University \quad
    $^{\circ}$Sequor Robotics}
}

\begin{document}
\maketitle
\begin{abstract}
We introduce \textbf{CoFields}, a new representation that reformulates 3D instance segmentation as learning a continuous co-membership field.
Our central idea is to model object relations over a continuous edge space, directly predicting whether any two 3D locations belong to the same object.
We learn this field from multiview masks using Gaussian basis functions, each jointly modeling relations between two spatial neighborhoods.
Their endpoint centers are learned independently of the Gaussians used for scene reconstruction, allowing the bases to adapt to instance structure and connect spatially separated object parts.
Experiments on ScanNet++ and Replica demonstrate that CoFields outperforms prior methods in category-agnostic 3D instance segmentation.
We further show that the recovered instances, coupled with language features, improve open-vocabulary semantic segmentation on both datasets.
\end{abstract}    
\section{Introduction}
\label{sec:intro}

\begin{figure}[t]
\centering
\includegraphics[width=\linewidth]{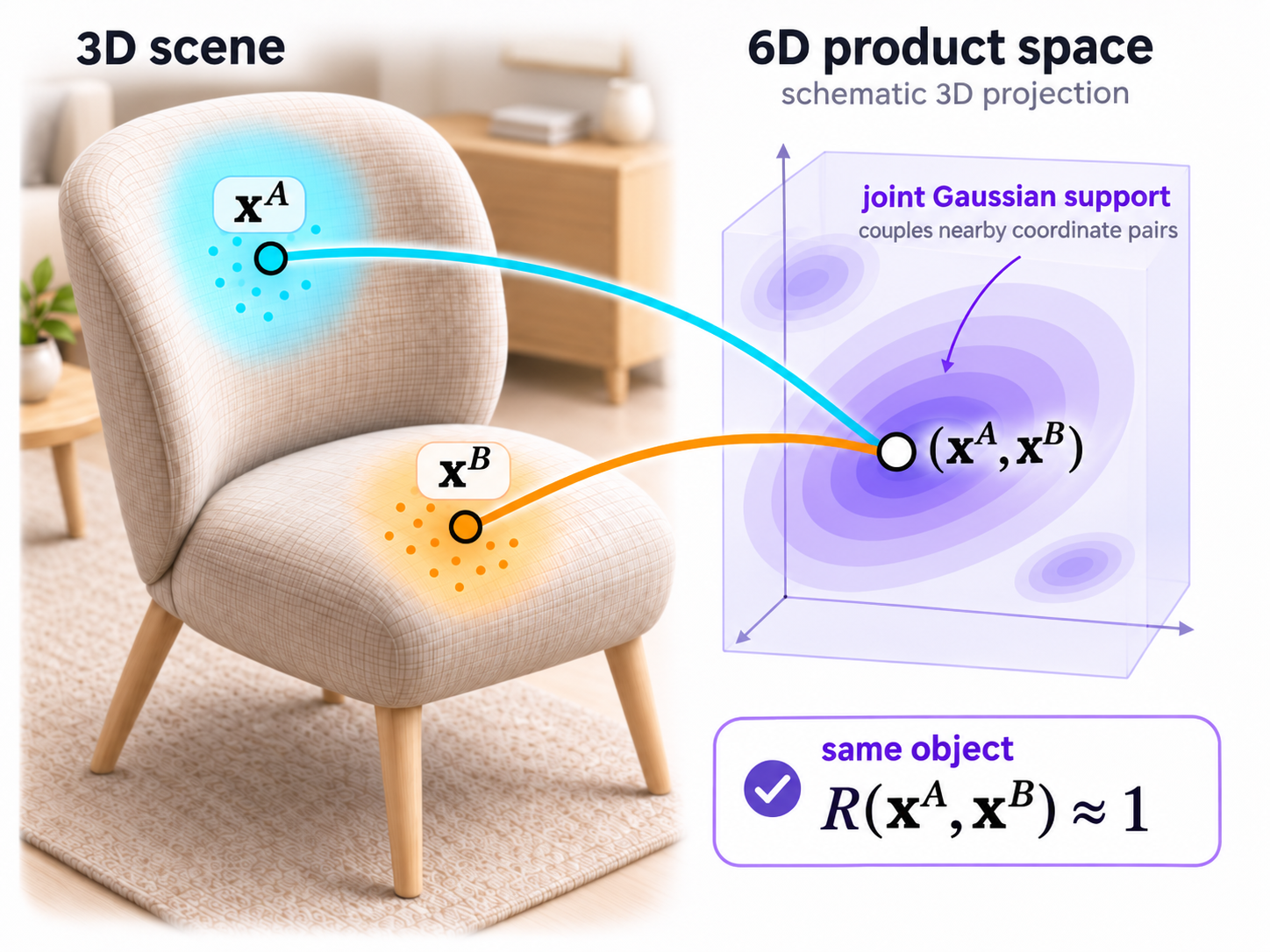}

\caption{
\textbf{CoFields models co-membership in continuous edge space.}
Two 3D locations $\mathbf{x}^{A}$ and $\mathbf{x}^{B}$ define a point in the six-dimensional product space $\mathbb{R}^{3}\times\mathbb{R}^{3}$, which we refer to as continuous edge space.
Each Gaussian basis models a joint neighborhood of coordinate pairs, with endpoint centers learned independently of the reconstruction Gaussians.
Combining these bases yields a field $R(\mathbf{x}^{A},\mathbf{x}^{B})$ that predicts whether the two locations belong to the same object.
The six-dimensional space is shown through a schematic 3D projection.
}

\label{fig:teaser}
\end{figure}

Recovering individual objects in 3D scenes supports robotic interaction~\citep{jatavallabhula2023conceptfusion, rashid2023lerftogo}, scene editing~\citep{wang2024gaussianeditor, ye2024gaussiangrouping}, and spatial reasoning~\citep{gu2024conceptgraphs, koch2025relationfield}.
Recent advances in 3D Gaussian Splatting enable detailed scene reconstruction from posed images~\citep{kerbl20233dgs, lu2024scaffoldgs}, while foundation segmentation models provide object masks in individual views~\citep{kirillov2023sam, ravi2025sam2}.
Recovering consistent 3D instances nevertheless requires determining which partially observed surfaces belong together across views.
Occlusions limit which object parts are visible simultaneously, and spatial proximity alone cannot distinguish parts of the same object from surfaces belonging to neighboring objects.

Existing approaches commonly infer whether scene elements belong together from similarities between learned pointwise instance features~\citep{bhalgat2023contrastivelift, ye2024gaussiangrouping, wu2024opengaussian}.
Graph-based methods use pairwise affinities to group masks, primitives, or regions into object instances~\citep{yan2024maskclustering, yin2024sai3d, li2025instancegaussian, cha2027pairgs}.
For a scene represented by $N$ Gaussians, these relations can be expressed as a graph with one node per Gaussian and edge affinities indicating whether two Gaussians belong to the same object.
To avoid the $\mathcal{O}(N^2)$ cost of evaluating and storing all pairwise affinities, existing methods use coarser graph nodes or select sparse connections through spatial adjacency~\citep{guo2024samgraph, li2025instancegaussian} or feature descriptors~\citep{cha2027pairgs}.
Edge selection introduces a trade-off: restrictive neighborhoods can omit useful links between separated object parts, while broader candidate sets increase affinity-evaluation cost.
This trade-off motivates exploiting the spatial structure shared by related edges: a relation between two object parts extends across many pairs of locations on their respective surfaces.
Modeling these pairs jointly would allow parameters and supervision to be shared across neighborhoods of relations, without explicitly storing an edge for every pair.

We introduce \textbf{CoFields}, a continuous co-membership field that predicts whether two 3D locations belong to the same object.
CoFields extends this discrete graph formulation to a \emph{continuous edge space}, where each edge is specified by two 3D endpoint coordinates.
Together, these coordinates define a point in the six-dimensional product space $\mathbb{R}^{3}\times\mathbb{R}^{3}$.
To model neighborhoods of edges jointly, we parameterize the field using learnable Gaussian basis functions, each relating two spatial neighborhoods.
These neighborhoods must adapt to instance structure, so we optimize their endpoint centers as free 3D coordinates independently of the fixed reconstruction Gaussians.
The joint covariance controls their spatial extent separately from the distance between their centers.
A basis can therefore connect localized neighborhoods on a chair's seat and backrest without enlarging either neighborhood to span the space between them (Fig.~\ref{fig:teaser}).

We learn CoFields from multiview masks, using rendering contributions to measure whether pairs of scene locations appear in the same mask.
Because masks may split an object or merge different objects, we treat mask agreement as a noisy measurement of co-membership and learn the corresponding error rates.
Two locations belonging to the same object should also agree on which other locations belong to that object.
We therefore introduce a consistency loss that encourages this agreement for pairs consistently associated by the multiview masks.
To recover objects from the learned relations, we fix one endpoint as a reference point and evaluate the field over other scene locations.
The resulting membership predictions define initial regions, which we merge into disjoint instances without specifying the number of objects in advance.
For open-vocabulary semantic segmentation, we aggregate language-aligned image features within each recovered instance and compare them with text embeddings~\citep{radford2021clip, takmaz2023openmask3d, li2025instancegaussian}.

Experiments on ScanNet++~\citep{yeshwanth2023scannetpp} and Replica~\citep{straub2019replica} demonstrate that CoFields outperforms prior methods in category-agnostic 3D instance segmentation.
The recovered instances also improve open-vocabulary 3D semantic segmentation on both datasets.
Our contributions are:
\begin{itemize}
    \item We introduce a continuous edge-space representation of 3D instance structure, using Gaussian bases with independently learned endpoint centers and joint covariances to model relations between spatial neighborhoods.
    \item We develop a learning objective that accounts for mask splitting and merging and encourages locations belonging to the same object to make consistent membership predictions.
    \item We decode the field into disjoint instances through reference queries and region merging, and extend the recovered instances to open-vocabulary semantic segmentation through language-feature aggregation.
\end{itemize}
\section{Related Work}
\label{sec:related}


\paragraph{Pointwise representations for 3D instance segmentation.}
Image-supervised approaches commonly encode instance identity through labels or features defined at individual 3D locations.
Neural radiance fields~\citep{mildenhall2020nerf} have been extended to lift image masks into consistent 3D labels~\citep{siddiqui2023panopticlifting, cen2023sa3d} and to learn instance features through contrastive, scale-conditioned, or hierarchical supervision~\citep{bhalgat2023contrastivelift, kim2024garfield, ying2024omniseg3d}.
Gaussian-based approaches attach instance features to scene primitives and learn them from multiview masks to support object grouping~\citep{ye2024gaussiangrouping, cen2025saga, wu2024opengaussian, li2025instancegaussian}.
CoFields instead directly represents co-membership between pairs of 3D locations, using relation bases optimized independently of the reconstruction Gaussians.


\paragraph{Pairwise relations in 3D scenes.}
Graph-based approaches infer affinities from multiview masks and group masks, superpoints, or Gaussian primitives~\citep{yan2024maskclustering, yin2024sai3d, guo2024samgraph, cha2027pairgs}.
Their direct connections depend on the graph nodes and candidate edges selected for affinity evaluation.
RelationField~\citep{koch2025relationfield} learns an implicit neural field of language-aligned relationships between queried locations, with instance grouping handled by a separate pointwise embedding.
CoFields directly represents symmetric co-membership using explicit Gaussian bases over continuous edge space and recovers instances from queries to this field.
Each basis models a neighborhood of coordinate pairs through independently learned endpoint centers and joint covariance, sharing relation information across spatial neighborhoods.


\paragraph{Open-vocabulary 3D scene understanding.}
Open-vocabulary methods transfer language-aligned visual features into 3D maps~\citep{jatavallabhula2023conceptfusion, peng2023openscene}, neural fields~\citep{kerr2023lerf, engelmann2024opennerf}, or Gaussian representations~\citep{zhou2024feature3dgs, shi2024legaussians, qin2024langsplat, lee2026embodiedsplat}.
Instance-level approaches associate semantic information with recovered object regions through visual-feature aggregation~\citep{lu2023ovir3d, takmaz2023openmask3d, nguyen2024open3dis, wu2024opengaussian, li2025instancegaussian} or multiview open-vocabulary detector predictions~\citep{boudjoghra2025openyolo3d}.
We adopt instance-level feature aggregation, attaching language-aligned image features to the final merged instances recovered by CoFields and assigning semantic labels through similarity to text embeddings.

\section{Method}
\label{sec:method}

\begin{figure*}[t]
\centering
\includegraphics[width=\linewidth]{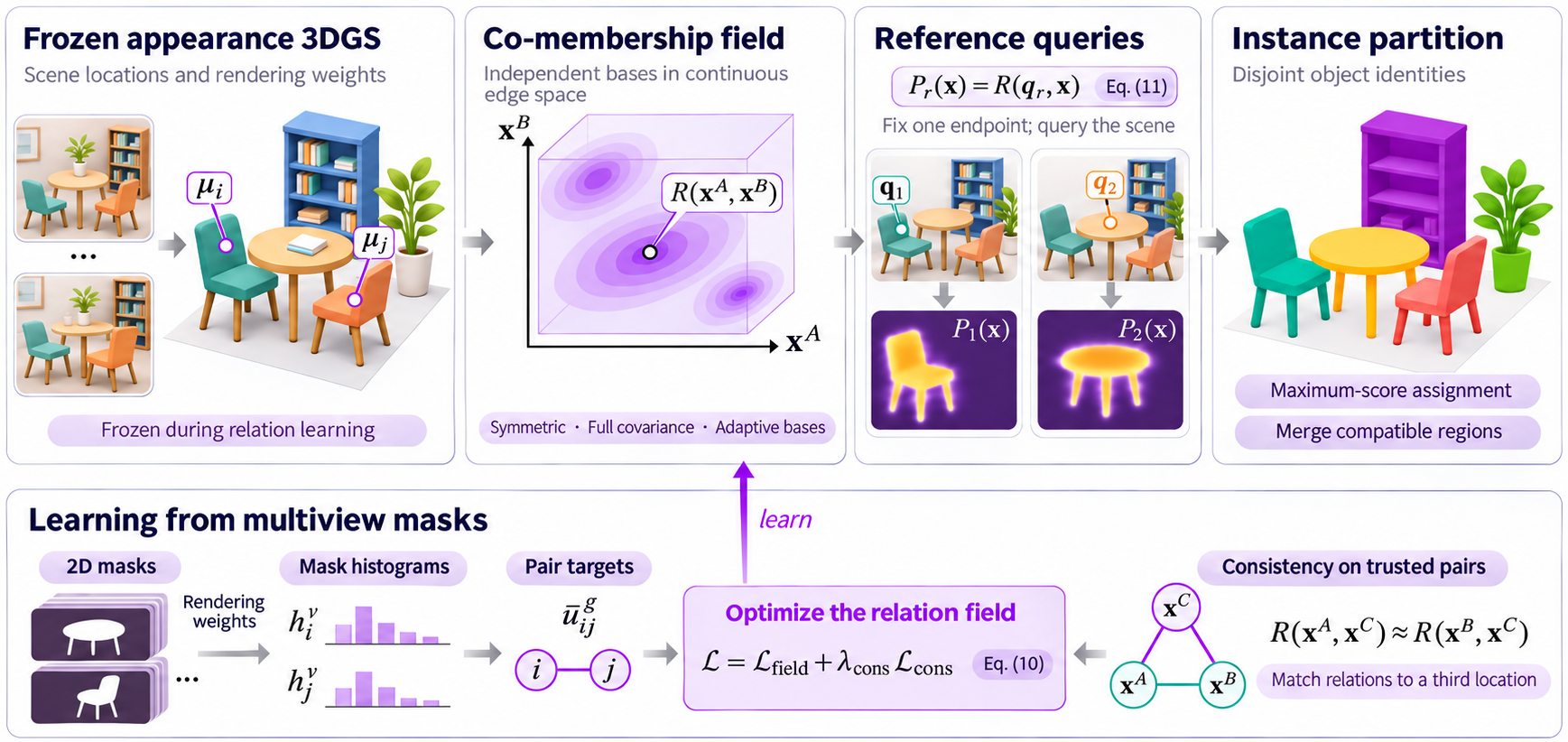}

\caption{
\textbf{Overview of CoFields.}
A frozen 3DGS reconstruction provides supervision coordinates and rendering weights.
Independent Gaussian bases with freely optimized endpoint centers and full joint covariances define a symmetric co-membership field over continuous edge space.
Rendering-weighted multiview mask histograms provide soft same-mask targets for the field loss $\mathcal{L}_{\mathrm{field}}$, while $\mathcal{L}_{\mathrm{cons}}$ encourages reliably associated locations to agree on their relations to other locations.
Reference queries produce membership proposals, which are decoded into disjoint instances through thresholded maximum-score assignment and merging of compatible regions.
Heatmaps show membership scores; distinct colors denote decoded instances.
}

\label{fig:framework}
\end{figure*}

Given posed RGB images and per-image segmentation masks, our goal is to recover individual 3D object instances.
We first reconstruct the scene as a set of appearance Gaussians $\mathcal{G}=\{\mathcal{G}_i\}_{i=1}^{N}$, where $\mathcal{G}_i=\{\boldsymbol{\mu}_i,\boldsymbol{\Sigma}_i,\alpha_i,\mathbf{c}_i\}$ contains its center, covariance, opacity, and color.
We freeze this reconstruction and learn a separate co-membership field over pairs of 3D locations.
Multiview masks supervise which locations belong together, while a consistency objective encourages locations associated with the same object to agree on its extent.
We recover instances by querying the learned field and merging compatible regions.
Figure~\ref{fig:framework} summarizes the method.

\subsection{Gaussian Co-membership Fields}
\label{sec:field}


Let $\Omega\subset\mathbb{R}^{3}$ denote the scene domain and $\{\mathcal{O}_{k}\}^{K}_{k=1}$ its unknown partition into $K$ object regions.
For two locations $\mathbf{x}^{A},\mathbf{x}^{B}\in\Omega$, the ideal co-membership relation is 
\begin{equation}
    R^{\star}(\mathbf{x}^{A},\mathbf{x}^{B})=
    \sum^{K}_{k=1}
    \mathbf{1}[\mathbf{x}^{A}\in\mathcal{O}_{k}]
    \,\mathbf{1}[\mathbf{x}^{B}\in\mathcal{O}_{k}],
    \label{eq:ideal}
\end{equation}
where $\mathbf{1}[\cdot]$ is the indicator function.
The relation is defined over the continuous edge space $\Omega\times\Omega$, with each coordinate pair specifying two 3D endpoints.
Each object contributes a region $\mathcal{O}_{k}\times\mathcal{O}_{k}$ containing all pairs of locations belonging to that object.
We approximate this binary relation with a continuous field $R\colon\Omega\times\Omega\rightarrow(0,1)$.


We represent the field using $M$ Gaussian bases $\mathcal{B}=\{\mathcal{B}_{m}\}_{m=1}^{M}$ over the concatenated coordinate $\bar{\mathbf{x}}=[\mathbf{x}^{A};\mathbf{x}^{B}]\in\mathbb{R}^{6}$.
Each basis $\mathcal{B}_{m}=\{\boldsymbol{\nu}_{m},\boldsymbol{\Lambda}_{m},\beta_{m}\}$ has a learnable center $\boldsymbol{\nu}_{m}\in\mathbb{R}^{6}$, a positive-definite joint covariance $\boldsymbol{\Lambda}_{m}\in\mathbb{R}^{6\times6}$, and a signed coefficient $\beta_{m}\in\mathbb{R}$.
The two endpoint centers contained in $\boldsymbol{\nu}_{m}$ are optimized as free 3D coordinates independently of the frozen appearance Gaussians.
Each basis can therefore adapt its location and shape in edge space without being restricted to a pair of reconstruction primitives.
Since co-membership does not depend on endpoint order, we symmetrize the Gaussian response $g_m$ to obtain the basis response $\phi_m$:
\begin{equation}
\begin{aligned}
    g_{m}(\mathbf{x}^{A},\mathbf{x}^{B})
    &=\exp{\left[
        -\tfrac{1}{2}(\bar{\mathbf{x}}-\boldsymbol{\nu}_{m})^{\top}
        \boldsymbol{\Lambda}^{-1}_{m}
        (\bar{\mathbf{x}}-\boldsymbol{\nu}_{m})
    \right]},\\
    \phi_{m}(\mathbf{x}^{A},\mathbf{x}^{B})
    &=\tfrac{1}{2}\left[
        g_{m}(\mathbf{x}^{A},\mathbf{x}^{B})+
        g_{m}(\mathbf{x}^{B},\mathbf{x}^{A})
    \right].
    \label{eq:pair_basis}
\end{aligned}
\end{equation}
With a learnable bias $b$ and sigmoid function $\sigma$, the relation logit $\ell$ and co-membership field $R$ are
\begin{equation}
\begin{aligned}
    \ell(\mathbf{x}^{A},\mathbf{x}^{B})
    &=b+\sum^{M}_{m=1}\beta_{m}\phi_{m}(\mathbf{x}^{A},\mathbf{x}^{B}),\\
    R(\mathbf{x}^{A},\mathbf{x}^{B})
    &=\sigma\left(
        \ell(\mathbf{x}^{A},\mathbf{x}^{B})
    \right).
    \label{eq:cofield}
\end{aligned}
\end{equation}
By construction, $R(\mathbf{x}^{A},\mathbf{x}^{B})=R(\mathbf{x}^{B},\mathbf{x}^{A})$.
Positive coefficients increase the co-membership logit, while negative coefficients decrease it, with each contribution weighted by the corresponding basis response.
The basis centers and covariances thus determine the neighborhoods of coordinate pairs over which these contributions are concentrated.


\paragraph{Endpoint correlation.}
To describe the spatial extent of each endpoint neighborhood and the coupling between them, we write the joint center and covariance in blocks:
\begin{equation}
    \boldsymbol{\nu}_{m}=
    \begin{bmatrix}
        \boldsymbol{\nu}^{A}_{m}\\
        \boldsymbol{\nu}^{B}_{m}
    \end{bmatrix},\qquad
    \boldsymbol{\Lambda}_{m}=
    \begin{bmatrix}
        \mathbf{A}_{m} & \mathbf{C}_{m}\\
        \mathbf{C}^{\top}_{m} & \mathbf{B}_{m}
    \end{bmatrix}.
    \label{eq:joint_covariance}
\end{equation}
Here, $\boldsymbol{\nu}^{A}_{m},\boldsymbol{\nu}^{B}_{m}\in\mathbb{R}^{3}$ locate the endpoint neighborhoods, while the marginal covariances $\mathbf{A}_{m},\mathbf{B}_{m}\in\mathbb{R}^{3\times3}$ control their spatial extent.
The distance between the centers does not constrain these covariances, allowing a basis to relate distant object parts while remaining localized around both.
The cross-covariance $\mathbf{C}_{m}\in\mathbb{R}^{3\times3}$ models correlated spatial variation between the two endpoint neighborhoods.
Appendix~\ref{app:covariance} details the covariance parameterization used to maintain positive definiteness.

\subsection{Learning from Multiview Masks}
\label{sec:supervision}

Feature-based methods learn instance representations through mask-based losses on rendered feature maps~\citep{ye2024gaussiangrouping, li2025instancegaussian}.
We instead supervise the field $R$ directly at sampled pairs of 3D coordinates using soft same-mask labels constructed from the fixed reconstruction's rendering-weighted mask associations.
Our training objective accounts for errors in these labels and encourages consistent membership predictions among locations reliably associated with the same object.


\paragraph{Constructing pairwise labels.}
For each reconstruction center $\boldsymbol{\mu}_{i}$, we construct a distribution over mask labels using the rendering contributions of appearance Gaussian $i$.
For view $v$, let $m^{v}(p)$ denote the mask assignment at pixel $p$, and let $U^{v}$ contain labeled pixels with sufficient rendering coverage.
The assignment to mask $l$ is a weighted average of its pixel indicator, with front-to-back rendering contributions $w^{v}_{i}(p)$ as weights:
\begin{equation}
    h^{v}_{i}(l)=
    \frac{
        \sum_{p\in U^{v}}
        w^{v}_{i}(p)\,\mathbf{1}[m^{v}(p)=l]
    }{
        \sum_{p\in U^{v}}
        w^{v}_{i}(p)
    }.
    \label{eq:mask_histogram}
\end{equation}
For $i$ and $j$ with nonzero total contributions over $U^{v}$, the inner product of these distributions gives the soft same-mask label for $(\boldsymbol{\mu}_{i},\boldsymbol{\mu}_{j})$:
\begin{equation}
    u^{v}_{ij}=
    \sum_{l}h^{v}_{i}(l)\,h^{v}_{j}(l).
    \label{eq:mask_agreement}
\end{equation}
We construct a finite pool of reconstruction-center pairs and precompute their multiview mask statistics.
During training, we sample minibatches from candidate pairs whose endpoints have valid mask observations in at least one common view, avoiding exhaustive evaluation of all $N^2$ combinations.
For each sampled pair, we evaluate $R$ at $\mathbf{x}^{A}=\boldsymbol{\mu}_{i}$ and $\mathbf{x}^{B}=\boldsymbol{\mu}_{j}$; these are supervision coordinates, while the relation-basis centers remain independently optimized.


\paragraph{Learning from noisy masks.}
Same-mask agreement is an imperfect proxy for co-membership because image masks may separate parts of one object or combine different objects.
Within each group $g$ of similar camera poses, we aggregate observations into a weighted agreement $\bar{u}^{g}_{ij}$, assigning greater weight to observations whose mask-assignment distributions concentrate on individual masks.
To account for splitting and merging, we learn $p^{\mathrm{same}}_{g}$ and $p^{\mathrm{diff}}_{g}$, the probabilities of same-mask agreement for same-object and different-object pairs, respectively.
These probabilities map the field's co-membership prediction to the expected mask agreement:
\begin{equation}
    \widehat{u}^{g}_{ij}=
    p^{\mathrm{same}}_{g}R(\mathbf{x}^{A},\mathbf{x}^{B})+
    p^{\mathrm{diff}}_{g}\left[1-R(\mathbf{x}^{A},\mathbf{x}^{B})\right].
    \label{eq:observation_model}
\end{equation}
We optimize these probabilities jointly with the field under $0<p^{\mathrm{diff}}_{g}<p^{\mathrm{same}}_{g}<1$ and stabilize their estimation with a Bernoulli KL regularizer $\mathcal{L}_{\mathrm{noise}}$ toward fixed reference probabilities.

For a minibatch $\mathcal{D}$ of supported pair-group observations $(i,j,g)$, let $W^{g}_{ij}$ denote normalized weights that account for observation support and balance contributions across view groups and scene locations.
The field fitting loss is
\begin{equation}
    \mathcal{L}_{\mathrm{field}}=
    \sum_{(i,j,g)\in\mathcal{D}}
    W^{g}_{ij}\operatorname{BCE}\left(
        \bar{u}^{g}_{ij},\widehat{u}^{g}_{ij}
    \right)+\lambda_{\mathrm{noise}}\mathcal{L}_{\mathrm{noise}},
    \label{eq:training_loss}
\end{equation}
where $\operatorname{BCE}$ denotes binary cross-entropy and $\lambda_{\mathrm{noise}}$ controls the noise regularization strength.
Appendix~\ref{app:mask_statistics} details pair construction and sampling, observation aggregation and weighting, and the noise model.


\paragraph{Co-membership consistency.}
Two locations belonging to the same object should agree about their relations to any third location.
We encourage this property using trusted positive pairs identified through consistently high multiview mask agreement, with a confidence $\omega_{ij}\in[0,1]$ assigned to each pair.

We sample triples $(i,j,t)\in\mathcal{T}$ consisting of a trusted pair $(i,j)$ and a third location $\mathbf{x}^{C}=\boldsymbol{\mu}_{t}$.
With $\mathbf{x}^{A}=\boldsymbol{\mu}_{i}$ and $\mathbf{x}^{B}=\boldsymbol{\mu}_{j}$, we penalize disagreement about the third location:
\begin{equation}
    \mathcal{L}_{\mathrm{cons}}=
    \frac{
        \sum_{(i,j,t)\in\mathcal{T}}\omega_{ij}\left[
            R(\mathbf{x}^{A},\mathbf{x}^{C})-
            R(\mathbf{x}^{B},\mathbf{x}^{C})
        \right]^{2}
    }{
        \sum_{(i,j,t)\in\mathcal{T}}\omega_{ij}
    }.
    \label{eq:consistency}
\end{equation}
Third locations are sampled from both trusted-positive neighbors and reconstruction centers across the scene, encouraging agreement within associated regions and over other scene locations.
The field loss supplies the complementary constraints for separating different objects.
The total training objective is
\begin{equation}
    \mathcal{L}=
    \mathcal{L}_{\mathrm{field}}+
    \lambda_{\mathrm{cons}}\mathcal{L}_{\mathrm{cons}},
    \label{eq:training_objective}
\end{equation}
where $\lambda_{\mathrm{cons}}$ controls the consistency strength.
Appendix~\ref{app:consistency} specifies trusted-pair selection, confidence weights, triple sampling, and the regularization schedule.


\paragraph{Adaptive growth and pruning.}
We initialize relation bases at sampled coordinate pairs and adapt their number during training.
To allocate capacity where predictions require correction, we insert bases at pairs with large gradients of $\mathcal{L}_{\mathrm{field}}$ with respect to the relation logit and prune bases with persistently small coefficient magnitudes.
Appendix~\ref{app:optimization} details initialization, growth, pruning, and optimization settings.

\subsection{Instance Partitioning}
\label{sec:partition}

We recover instances on a set of scene locations $\mathcal{X}=\{\mathbf{x}_{i}\}$ by converting reference queries into initial object regions and merging compatible fragments.
For evaluation, $\mathcal{X}$ consists of the original mesh vertices.


\paragraph{Generating initial regions.}
Fixing one endpoint at a reference point $\mathbf{q}_{r}\in\mathcal{X}$ gives a membership proposal $P_{r}$ that predicts which scene locations belong to the reference point's object:
\begin{equation}
    P_{r}(\mathbf{x})=R(\mathbf{q}_{r},\mathbf{x}).
    \label{eq:membership_proposal}
\end{equation}
To cover the scene, we progressively select new references from locations whose scores under every accepted proposal fall below a membership threshold $\tau$.
After retaining $J>0$ proposals, we assign each location to its highest-scoring proposal when that score reaches $\tau$:
\begin{equation}
    \tilde{k}(\mathbf{x})=
    \begin{cases}
        \displaystyle\arg\max_{1\leq r\leq J}
        \,P_{r}(\mathbf{x}),
        &\displaystyle\max_{1\leq r\leq J}
        \,P_{r}(\mathbf{x})\geq\tau,\\
        0,&\mathrm{otherwise}.
    \end{cases}
    \label{eq:initial_assignment}
\end{equation}
The nonzero labels define disjoint initial regions, while $0$ denotes an unassigned location.
Appendix~\ref{app:reference_selection} details reference selection and proposal retention.


\paragraph{Merging regions.}
Different reference queries may recover different parts of the same object, producing several initial regions.
Although these regions have disjoint labels, their underlying membership proposals can assign high scores to the same locations.
We quantify this overlap on a shared sample of scene locations as the fraction of the smaller high-confidence proposal support shared by both proposals.

Proposal overlap and multiview mask agreement jointly determine whether two regions can be merged.
Let $A_{rs}\in\{0,1\}$ indicate whether regions $r$ and $s$ have sufficient shared support and proposal overlap, together with positive mask agreement and limited contradictions.
To prevent a single compatible pair from joining otherwise incompatible groups, we merge two groups only when $A_{rs}=1$ for every region $r$ in one group and every region $s$ in the other.

After merging, let $\pi(r)$ map initial region $r$ to its resulting group, with $\pi(0)=0$.
The final instance label is
\begin{equation}
    \hat{k}(\mathbf{x})=
    \pi(\tilde{k}(\mathbf{x})).
    \label{eq:instance_assignment}
\end{equation}
The resulting instances remain disjoint, and unassigned locations retain label $0$.
Once the references and $\pi$ are fixed, the same assignment can be evaluated at arbitrary scene coordinates.
Appendix~\ref{app:region_merging} specifies the overlap calculation, compatibility tests, and merging procedure.


\paragraph{Open-vocabulary segmentation.}
We obtain open-vocabulary semantic labels by associating each recovered instance with an aggregated language-aligned image feature~\citep{takmaz2023openmask3d,li2025instancegaussian}.
For each instance $k>0$, we match its rendered masks to 2D image masks across selected views.
A frozen language-aligned image encoder supplies features for the matched masks, which we aggregate and normalize to obtain an instance feature $\mathbf{f}_{k}\in\mathbb{R}^{d}$.

The corresponding text encoder maps each query $q$ in a vocabulary $\mathcal{Q}$ to a unit-normalized feature $\mathbf{t}(q)\in\mathbb{R}^{d}$.
We compare the instance and query features by cosine similarity, assigning each instance the semantic label of its highest-scoring query.
Each location with an assigned instance and a valid instance feature inherits this label:
\begin{equation}
\begin{aligned}
    s_{k}(q)
    &=\mathbf{f}^{\top}_{k}\mathbf{t}(q),\\
    \hat{y}(\mathbf{x})
    &=\arg\max_{q\in\mathcal{Q}}
    \,s_{\hat{k}(\mathbf{x})}(q).
    \label{eq:language_attachment}
\end{aligned}
\end{equation}
Locations without an instance or a valid aggregated feature remain semantically unassigned.
Appendix~\ref{app:feature_aggregation} details view selection, mask matching, and feature aggregation.

\section{Experiments}
\label{sec:experiments}

\begin{table*}[t]

\caption{
\textbf{Category-agnostic 3D instance segmentation on ScanNet++ and Replica.}
}
\label{tab:instance_segmentation}

\centering
\small
\resizebox{\textwidth}{!}{
\begin{tabular}{@{}lrrrrrr@{}}
\toprule
& \multicolumn{3}{c}{ScanNet++}
& \multicolumn{3}{c}{Replica} \\
\cmidrule(lr){2-4}\cmidrule(lr){5-7}
Method
& mIoU (\%) $\uparrow$
& mAcc@0.25 (\%) $\uparrow$
& mAcc@0.50 (\%) $\uparrow$
& mIoU (\%) $\uparrow$
& mAcc@0.25 (\%) $\uparrow$
& mAcc@0.50 (\%) $\uparrow$ \\
\midrule
MaskClustering~\cite{yan2024maskclustering}
& 33.74 & 53.20 & 34.50
& 23.34 & 40.81 & 17.99 \\
GaussianGrouping~\cite{ye2024gaussiangrouping}
& 14.40 & 19.24 & 1.23
& 14.04 & 21.58 & 2.96 \\
SAGA~\cite{cen2025saga}
& 25.44 & 40.29 & 18.87
& 17.47 & 26.96 & 9.86 \\
OpenGaussian~\cite{wu2024opengaussian}
& 24.09 & 39.42 & 10.68
& 18.12 & 29.12 & 5.46 \\
InstanceGaussian~\cite{li2025instancegaussian}
& 31.94 & 46.04 & 27.03
& 21.67 & 32.49 & 16.21 \\
\midrule
CoFields (ours)
& \textbf{39.18} & \textbf{61.21} & \textbf{37.26}
& \textbf{26.99} & \textbf{44.87} & \textbf{22.61} \\
\bottomrule
\end{tabular}
}

\end{table*}
\begin{figure*}[t]
\centering
\includegraphics[width=\linewidth]{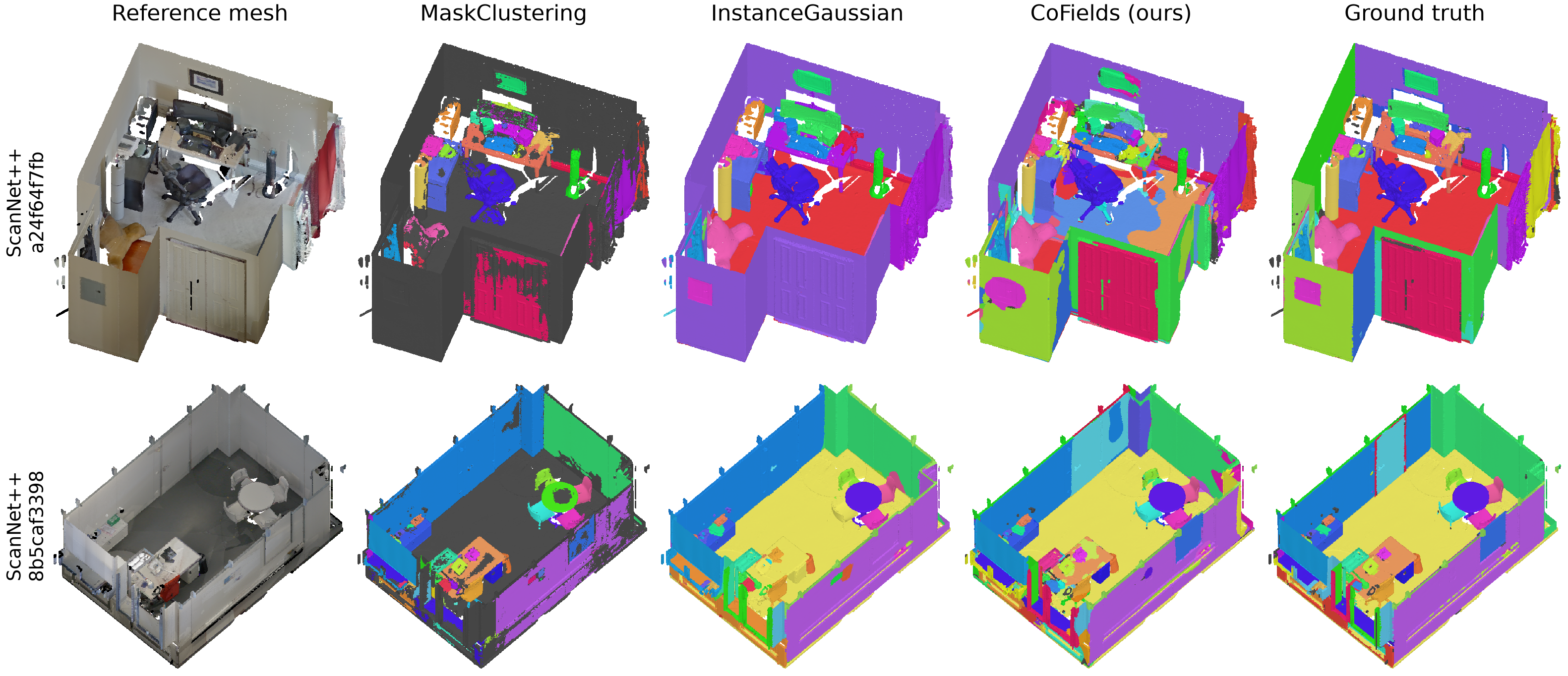}

\caption{
\textbf{Qualitative comparison of category-agnostic 3D instance segmentation on ScanNet++.}
Colors denote individual instances and are matched to ground truth for visualization; gray indicates unassigned vertices.
All methods are displayed on the same mesh with identical viewpoints and cutaways.
}

\label{fig:instance_qualitative}
\end{figure*}
\begin{table*}[t]

\caption{
\textbf{Open-vocabulary 3D semantic segmentation with common language attachment.}
}
\label{tab:open_vocab}

\centering
\small
\begin{tabular}{@{}lrrrr@{}}
\toprule
& \multicolumn{2}{c}{ScanNet++ (20 classes)}
& \multicolumn{2}{c}{Replica (21 classes)} \\
\cmidrule(lr){2-3}\cmidrule(lr){4-5}
Method
& mIoU (\%) $\uparrow$
& mAcc (\%) $\uparrow$
& mIoU (\%) $\uparrow$
& mAcc (\%) $\uparrow$ \\
\midrule
MaskClustering~\citep{yan2024maskclustering}
& 19.26 & 22.55
& 20.76 & 23.71 \\
GaussianGrouping~\citep{ye2024gaussiangrouping}
& 11.61 & 14.06
& 22.16 & 26.05 \\
SAGA~\citep{cen2025saga}
& 47.80 & 62.43
& 34.56 & 46.75 \\
OpenGaussian~\citep{wu2024opengaussian}
& 17.60 & 23.08
& 20.06 & 24.69 \\
InstanceGaussian~\citep{li2025instancegaussian}
& 46.60 & 60.90
& 35.70 & 46.64 \\
\midrule
CoFields (ours)
& \textbf{48.90} & \textbf{62.50}
& \textbf{40.55} & \textbf{50.13} \\
\bottomrule
\end{tabular}

\end{table*}

We evaluate CoFields on ScanNet++~\citep{yeshwanth2023scannetpp} and Replica~\citep{straub2019replica} for category-agnostic 3D instance segmentation and open-vocabulary 3D semantic segmentation.
Controlled ablations examine the contributions of endpoint coupling, co-membership consistency, region merging, and noise modeling and regularization, while analysis of the learned bases investigates how the field represents relations between spatially separated regions.


\subsection{Experimental Setup}
\label{sec:experimental_setup}

\paragraph{Datasets and supervision.}
We evaluate eight scenes each from ScanNet++ and Replica, selected for their detailed surface geometry and instance annotations.
All methods use the same training views and SAM ViT-H masks~\citep{ravi2025sam2}, extracted at the large-mask level of the LangSplat pipeline~\citep{qin2024langsplat}.
Gaussian-based methods use mesh-derived initialization, and MaskClustering receives depth rendered from an RGB reconstruction with the same initialization.
Predictions are evaluated at the original annotated mesh vertices, with instance and semantic annotations used only for evaluation.
We compare with MaskClustering, GaussianGrouping, SAGA, OpenGaussian, and InstanceGaussian.\footnote{Methods without publicly available implementations at the time of our experiments are omitted from the quantitative comparison.}
Appendices~\ref{app:datasets} and~\ref{app:baselines} provide the scene lists, input preparation, and baseline configurations.

\paragraph{Evaluation metrics.}
Following InstanceGaussian~\citep{li2025instancegaussian}, we independently match each ground-truth instance to the predicted region with the highest IoU, including annotated walls, floors, and ceilings as instances.
Instance mIoU averages the matched overlaps, and mAcc@0.25 and mAcc@0.50 measure the fraction of instances whose matched IoU strictly exceeds the respective threshold.
Semantic mIoU and mAcc average class IoU and recall over classes present in each scene's ground truth, with predictions drawn from the complete dataset vocabulary.
Unassigned predictions count as errors on evaluated vertices, and dataset scores average the eight scenes equally.
Appendix~\ref{app:metrics} specifies the full evaluation protocol.

\paragraph{Implementation details.}
We optimize 3DGS for 30,000 iterations, freeze the reconstruction, and train CoFields for 20,000 iterations.
The field starts with 4,096 full-covariance bases and adapts their number through growth and pruning up to a capacity of 16,384.
Each relation update uses 32,768 coordinate pairs and 512 consistency triples.
All scenes use the same configuration, including a membership threshold of $\tau=0.5$, and results are reported from final checkpoints with one seed per scene.
Appendix~\ref{app:optimization} provides the optimization and basis-adaptation settings.


\subsection{Category-Agnostic 3D Instance Segmentation}
\label{sec:instance_results}

\paragraph{Quantitative results.}
CoFields achieves the highest instance mIoU and recovery rates at both IoU thresholds on ScanNet++ and Replica (Table~\ref{tab:instance_segmentation}).
Its mIoU gains over the strongest baseline, MaskClustering, are 5.44 and 3.65 points, respectively.
The accompanying improvement at the stricter $0.50$ threshold shows that more ground-truth instances obtain substantial overlap with a predicted region.
The qualitative comparisons below examine the coverage and separation behavior underlying these aggregate results.
Per-scene results are provided in Appendix~\ref{app:instance_results}.

\paragraph{Qualitative results.}
Figure~\ref{fig:instance_qualitative} shows differences in both scene coverage and instance separation.
MaskClustering leaves substantial wall regions unassigned in the upper scene and much of the floor unassigned in the lower scene, while InstanceGaussian provides broader coverage but merges several foreground surfaces with the rear wall in the upper scene.
CoFields recovers these omitted regions and separates more of the foreground surfaces, bringing the partition into closer agreement with ground truth.
Local fragmentation remains around some objects and boundaries, particularly in the lower scene; additional comparisons and failure cases are presented in Appendix~\ref{app:qualitative_results} and Appendix~\ref{app:failure_cases}.


\subsection{Open-Vocabulary 3D Semantic Segmentation}
\label{sec:open_vocab_results}

\paragraph{Evaluation protocol.}
We assess the semantic usefulness of the recovered instances through a common language-attachment protocol.
Each method retains its geometry and recovered 3D instances, including MaskClustering's overlapping proposals.
All methods share a feature bank constructed from FastSAM~\citep{zhao2023fastsam} masks and frozen Mask-Adapter features~\citep{li2025maskadapter}.
Text prompts, mask-matching criteria, and feature-aggregation rules are identical across methods.
We use 20 query classes for ScanNet++ and the 21-class MP21 mapping for Replica, including wall, floor, ceiling, and \textit{other}.
Appendices~\ref{app:datasets} and~\ref{app:feature_aggregation} specify the vocabularies and language-attachment procedure.

\paragraph{Quantitative results.}
CoFields achieves the highest semantic mIoU and mAcc on both datasets under the common language-attachment protocol (Table~\ref{tab:open_vocab}).
Its advantage thus extends from category-agnostic instance recovery to semantic labeling with shared language features.
Because language features are attached to recovered instances, both coverage and separation matter: omitted surfaces remain unlabeled, while merging surfaces from different semantic classes can assign the same label to unrelated regions.
The results support the usefulness of the recovered regions for semantic prediction.


\subsection{Ablation Studies}
\label{sec:ablations}

\begin{table}[t]

\caption{
\textbf{Component ablations on ScanNet++.}
}
\label{tab:relation_ablation}

\centering
\small
\begin{tabular}{@{}llrr@{}}
\toprule
\multicolumn{4}{@{}l}{\textbf{(a) Endpoint correlation}} \\
\addlinespace[2pt]
\multicolumn{2}{@{}l}{Covariance}
& \shortstack{mIoU (\%) $\uparrow$}
& \shortstack{mAcc@0.50 (\%) $\uparrow$} \\
\midrule
\multicolumn{2}{@{}l}{Block-diagonal}
& 38.19 & 36.23 \\
\multicolumn{2}{@{}l}{Full joint}
& \textbf{39.18} & \textbf{37.26} \\
\midrule
\multicolumn{4}{@{}l}{\textbf{(b) Consistency and merging}} \\
\addlinespace[2pt]
Consistency
& Merging
& \shortstack{mIoU (\%) $\uparrow$}
& \shortstack{mAcc@0.50 (\%) $\uparrow$} \\
\midrule
$\times$ & $\times$
& 36.96 & 31.06 \\
$\checkmark$ & $\times$
& 37.52 & 32.85 \\
$\times$ & $\checkmark$
& 38.34 & 35.15 \\
$\checkmark$ & $\checkmark$
& \textbf{39.18} & \textbf{37.26} \\
\midrule
\multicolumn{4}{@{}l}{\textbf{(c) Noise modeling and regularization}} \\
\addlinespace[2pt]
Noise model
& $\mathcal{L}_{\mathrm{noise}}$
& \shortstack{mIoU (\%) $\uparrow$}
& \shortstack{mAcc@0.50 (\%) $\uparrow$} \\
\midrule
$\times$ & $\times$
& 38.43 & 35.63 \\
$\checkmark$ & $\times$
& 38.72 & 36.75 \\
$\checkmark$ & $\checkmark$
& \textbf{39.18} & \textbf{37.26} \\
\bottomrule
\end{tabular}

\end{table}
\begin{figure*}[t]
\centering
\includegraphics[width=\linewidth]{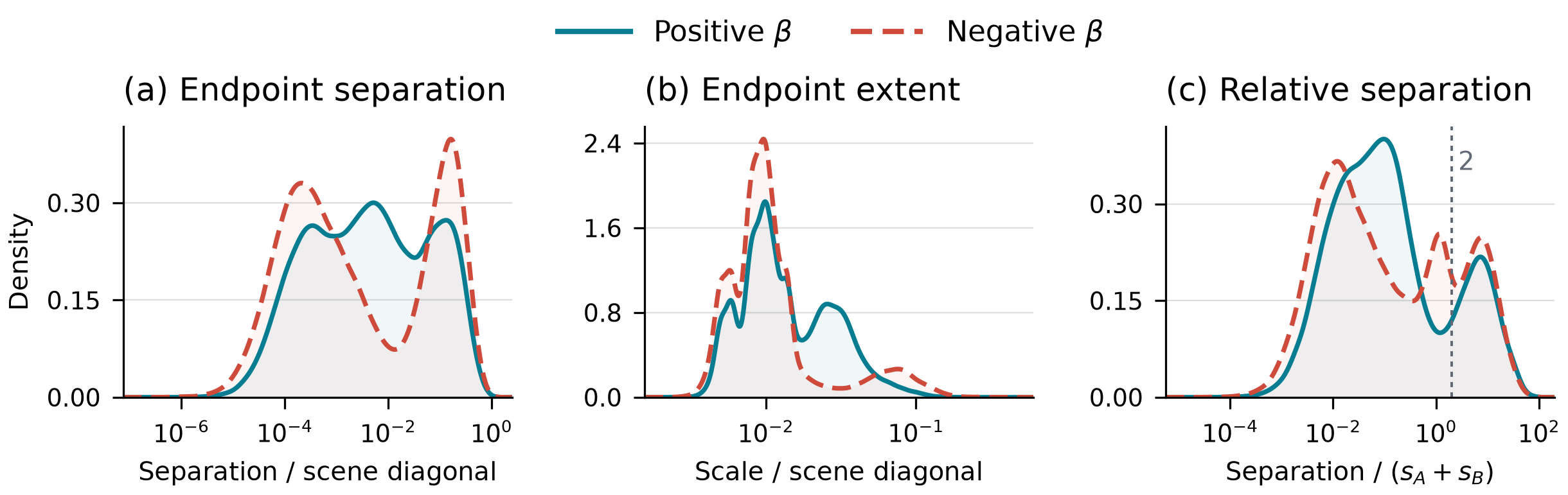}

\caption{
\textbf{Learned relation bases.}
Distributions of (a) endpoint separation, (b) endpoint neighborhood scale, and (c) relative separation $d/(s_A+s_B)$, shown separately for positive and negative coefficients.
Densities are estimated in $\log_{10}$ coordinates.
The vertical dashed line marks a relative separation of $2$.
}

\label{fig:basis_analysis}
\end{figure*}

We conduct the ablations on all eight ScanNet++ scenes using the same frozen reconstructions, supervision, and 20,000-iteration relation-training budget.
All configurations use adaptive growth and pruning, starting from 4,096 bases with a maximum capacity of 16,384.
Each comparison changes only the component under investigation.

\paragraph{Endpoint correlation.}
Table~\ref{tab:relation_ablation}(a) compares full joint covariance with block-diagonal covariance.
Both variants learn anisotropic neighborhoods around each endpoint, while the full model additionally learns how spatial variations at the two endpoints are coupled.
Enabling this coupling improves mIoU by 0.99 points and mAcc@0.50 by 1.03 points.
These gains support modeling the joint geometry of coordinate pairs beyond independently adapting the two endpoint neighborhoods.

\paragraph{Consistency and region merging.}
Table~\ref{tab:relation_ablation}(b) separates the effects of consistency during learning and region merging during decoding.
With merging enabled, adding consistency improves mIoU by 0.84 points, supporting the benefit of encouraging associated locations to agree on object membership.
For the field trained with consistency, merging improves mIoU by 1.66 points while keeping the field and reference proposals fixed.
The corresponding mAcc@0.50 gains are 2.11 and 4.41 points, respectively, indicating complementary improvements from learning consistent relations and consolidating compatible fragments.

\paragraph{Noise modeling and regularization.}
Table~\ref{tab:relation_ablation}(c) compares direct supervision without the noise model, the learned observation model without $\mathcal{L}_{\mathrm{noise}}$, and the full model.
Direct supervision treats observed mask agreement as the target co-membership, although masks may split an object or merge different objects.
Accounting for this discrepancy improves instance mIoU and mAcc@0.50, while regularizing the learned noise rates provides further gains.
These results support distinguishing noisy mask agreement from the underlying object relations.


\subsection{Analysis of Learned Relation Bases}
\label{sec:basis_analysis}

We examine whether the learned bases relate spatially separated neighborhoods while retaining localized extent around each endpoint.
Figure~\ref{fig:basis_analysis}(a,b) shows endpoint separation and neighborhood scale, normalized by the scene diagonal.
Neighborhood scale is the geometric mean of the six marginal principal standard deviations.
To assess separation relative to local extent, panel (c) plots $d/(s_A+s_B)$, where $d$ is the distance between endpoint centers and $s_A,s_B$ are the marginal standard deviations along the direction joining them.
We analyze positive and negative coefficients separately because they increase and decrease the co-membership logit, respectively.
Densities are estimated in $\log_{10}$ space, normalized separately for each coefficient sign within each scene, and averaged equally across scenes.

Averaged equally across the eight ScanNet++ scenes, 20.10\% of positive-coefficient bases and 22.33\% of negative-coefficient bases satisfy $d>2(s_A+s_B)$.
For these bases, the projections of the two $2\sigma$ marginal ellipsoids onto the connecting direction are disjoint.
These measurements show that learned bases represent relations between spatially separated neighborhoods while retaining localized extent at each endpoint.
Appendix~\ref{app:basis_analysis} provides measurement definitions, endpoint-displacement statistics, and additional visualizations.

\section{Conclusion}
\label{sec:conclusion}

We presented CoFields, a continuous co-membership field for category-agnostic 3D instance segmentation.
CoFields models relations over a continuous edge space using Gaussian bases whose endpoint centers and joint covariances are learned independently of the reconstruction Gaussians.
This allows the bases to adapt to instance structure and relate spatially separated regions while retaining localized support around each endpoint.
Learned from multiview masks, the field is decoded into disjoint instances that also support semantic labeling through instance-level language aggregation.
Experiments on ScanNet++ and Replica demonstrate improvements over prior methods in both 3D instance segmentation and open-vocabulary semantic segmentation.
\section*{LLM Usage Statement}

We used OpenAI ChatGPT and Codex to assist with language editing and manuscript organization, implementation and debugging of analysis code, feedback on experimental design and interpretation, and preparation of schematic illustrations.
The authors reviewed and verified the final mathematical arguments, implementations, experimental configurations, reported results, and interpretations, and assume full responsibility for the manuscript.

{
    \small
    \bibliographystyle{ieeenat_fullname}
    \bibliography{main}
}

\clearpage
\iftoggle{cvprfinal}{}{\setcounter{page}{1}}
\maketitlesupplementary
\appendix

\section{Implementation Details}
\label{app:training}

We first optimize the appearance reconstruction for 30,000 iterations and then freeze all reconstruction parameters.
The co-membership field is trained for a further 20,000 iterations using precomputed multiview mask statistics.
Unless stated otherwise, the iteration numbers in this section refer to relation-field optimization.
The same configuration is used for all ScanNet++ and Replica scenes.


\subsection{Covariance Parameterization}
\label{app:representation}
\label{app:covariance}

\paragraph{Endpoint neighborhoods.}
Each relation basis has independently optimized endpoint centers $\boldsymbol{\nu}_m^{A},\boldsymbol{\nu}_m^{B}\in\mathbb{R}^{3}$.
These centers are initialized from reconstruction centers but remain free coordinates during optimization.
Following 3DGS, we parameterize each marginal covariance using a rotation matrix $\mathbf{R}_m^{e}\in\mathrm{SO}(3)$ and a diagonal scaling matrix $\mathbf{S}_m^{e}$, where $e\in\{A,B\}$:
\begin{equation}
    \mathbf{S}_m^{e}=
    \operatorname{diag}\left(
        \exp{(\mathbf{a}_m^{e})}
    \right),
    \qquad
    \mathbf{a}_m^{e}\in\mathbb{R}^{3}.
    \label{eq:app_marginal_factor}
\end{equation}
The exponential is applied elementwise, and each rotation is represented by a normalized quaternion.
The marginal covariance matrices are
\begin{equation}
\begin{aligned}
    \mathbf{A}_m
    &=\mathbf{R}_m^{A}\mathbf{S}_m^{A}
    (\mathbf{S}_m^{A})^\top(\mathbf{R}_m^{A})^\top,\\
    \mathbf{B}_m
    &=\mathbf{R}_m^{B}\mathbf{S}_m^{B}
    (\mathbf{S}_m^{B})^\top(\mathbf{R}_m^{B})^\top.
\end{aligned}
\label{eq:app_marginal_covariance}
\end{equation}
The scales are strictly positive and optimized in log space.
They determine the spatial extent of each endpoint neighborhood independently of the distance between the endpoint centers.

\paragraph{Cross-covariance.}
We parameterize the normalized endpoint coupling as
\begin{equation}
    \mathbf{K}_m=
    \mathbf{U}_m
    \operatorname{diag}\left(
        0.99\tanh(\boldsymbol{\rho}_m)
    \right)
    \mathbf{V}_m^\top,
    \label{eq:app_normalized_coupling}
\end{equation}
where $\mathbf{U}_m,\mathbf{V}_m\in\mathrm{SO}(3)$ are represented by normalized quaternions and $\boldsymbol{\rho}_m\in\mathbb{R}^{3}$ is unconstrained.
The cross-covariance and full joint covariance are
\begin{equation}
\begin{aligned}
    \mathbf{C}_m
    &=\mathbf{R}_m^{A}\mathbf{S}_m^{A}
    \mathbf{K}_m
    (\mathbf{S}_m^{B})^\top(\mathbf{R}_m^{B})^\top,\\
    \boldsymbol{\Lambda}_m
    &=\begin{bmatrix}
        \mathbf{A}_m & \mathbf{C}_m\\
        \mathbf{C}_m^\top & \mathbf{B}_m
    \end{bmatrix}.
\end{aligned}
\label{eq:app_joint_covariance}
\end{equation}

This construction ensures positive definiteness.
To see this, define
\begin{equation}
    \mathbf{D}_m=
    \begin{bmatrix}
        \mathbf{R}_m^{A}\mathbf{S}_m^{A} & \mathbf{0}\\
        \mathbf{0} & \mathbf{R}_m^{B}\mathbf{S}_m^{B}
    \end{bmatrix}.
\end{equation}
Then
\begin{equation}
    \boldsymbol{\Lambda}_m=
    \mathbf{D}_m
    \begin{bmatrix}
        \mathbf{I} & \mathbf{K}_m\\
        \mathbf{K}_m^\top & \mathbf{I}
    \end{bmatrix}
    \mathbf{D}_m^\top.
    \label{eq:app_covariance_factorization}
\end{equation}
The strictly positive scales make $\mathbf{D}_m$ nonsingular, while $\|\mathbf{K}_m\|_2\leq0.99<1$.
Consequently, the Schur complement $\mathbf{I}-\mathbf{K}_m^\top\mathbf{K}_m$ is positive definite, which implies $\boldsymbol{\Lambda}_m\succ0$.

\paragraph{Numerical evaluation.}
We accelerate field queries using a spatial index over conservative bounds on truncated endpoint support.
Candidate bases are evaluated using the full joint Mahalanobis distance.
We evaluate both endpoint orders and omit ordered responses below
\begin{equation}
    \eta=
    \min\left(
        \frac{1}{255},
        \frac{\epsilon_{\ell}}
        {\max\left(\sum_m|\beta_m|,10^{-12}\right)}
    \right),
    \label{eq:app_response_threshold}
\end{equation}
where $\epsilon_{\ell}=10^{-3}$.


\subsection{Mask Supervision and Consistency}
\label{app:mask_statistics}
\label{app:mask_noise}
\label{app:consistency}

\paragraph{Precomputing supervision targets.}
We detail the precomputation of the multiview mask supervision introduced in Sec.~\ref{sec:supervision}.
Let $\mathcal{V}$ denote the training-view set.
For each view $v\in\mathcal{V}$, we accumulate the frozen reconstruction's front-to-back rendering contributions over valid mask pixels with sufficient rendering coverage.
After normalization, $h_i^v(l)$ describes the fraction of reconstruction Gaussian $i$'s accumulated contribution assigned to mask $l$.
Mask identifiers are local to each view.
For centers $\boldsymbol{\mu}_i$ and $\boldsymbol{\mu}_j$ with valid histograms in view $v$, their soft same-mask agreement is
\begin{equation}
    u_{ij}^{v}=
    \sum_l h_i^v(l)\,h_j^v(l).
    \label{eq:app_view_agreement}
\end{equation}

We aggregate these observations within eight groups of similar camera poses.
Each camera is represented by the concatenation of its position and unit optical-axis direction.
We normalize each position coordinate by its range over $\mathcal{V}$.
Starting from the first training view, we select eight representatives by farthest-point sampling in this descriptor space.
We assign each view to its nearest representative, with $\mathcal{V}_g\subseteq\mathcal{V}$ denoting the views assigned to group $g$.

We weight each observation according to the concentration of its endpoint histograms.
For each valid histogram, we define the scalar purity $c_i^v$ as the largest fraction of rendering contribution assigned to any single mask:
\begin{equation}
    c_i^v=\max_l h_i^v(l).
    \label{eq:app_histogram_purity}
\end{equation}
The pair's observation weight is
\begin{equation}
    \gamma_{ij}^{v}=
    \frac{c_i^v\,c_j^v}{|\mathcal{V}_g|},
    \qquad v\in\mathcal{V}_g.
    \label{eq:app_view_weight}
\end{equation}
We set $\gamma_{ij}^{v}=0$ if either endpoint lacks a valid histogram.
The purity factors reduce the weight of ambiguous mask assignments, while division by $|\mathcal{V}_g|$ normalizes contributions by the number of views in the group.

For each candidate pair and pose group, we store the total observation weight $E_{ij}^{g}$ and the weighted sum of same-mask agreements $S_{ij}^{g}$.
Their ratio gives the group-averaged target $\bar{u}_{ij}^{g}$:
\begin{equation}
\begin{aligned}
    E_{ij}^{g}
    &=\sum_{v\in\mathcal{V}_g}\gamma_{ij}^{v},\\
    S_{ij}^{g}
    &=\sum_{v\in\mathcal{V}_g}
        \gamma_{ij}^{v}u_{ij}^{v},\\
    \bar{u}_{ij}^{g}
    &=\frac{S_{ij}^{g}}{E_{ij}^{g}}.
\end{aligned}
\label{eq:app_grouped_statistics}
\end{equation}
Groups with $E_{ij}^{g}=0$ provide no observation for that pair.
We precompute the per-view histograms and evaluate pairwise statistics only for the candidate pairs defined below.
The resulting statistics are reused throughout relation training.

\paragraph{Pair sampling and observation weights.}
Let $\mathcal{E}$ denote the precomputed set of unordered candidate pairs $\{i,j\}$.
We combine three proposal sets:
\begin{equation}
    \mathcal{E}=
    \mathcal{E}_{\mathrm{base}}\cup
    \mathcal{E}_{\mathrm{random}}\cup
    \mathcal{E}_{\mathrm{patch}}.
    \label{eq:app_candidate_pairs}
\end{equation}
The bounded base set $\mathcal{E}_{\mathrm{base}}$ combines spatial-neighbor and rendering-based proposals.
Spatial proposals connect each reconstruction center to its eight nearest neighbors in Euclidean distance.
For rendering-based proposals, we sample same-mask and different-mask pixel pairs from training views.
At each pixel, we draw one contributing reconstruction Gaussian with probability proportional to its rendering contribution; the sampled indices define a candidate pair.
For $\mathcal{E}_{\mathrm{random}}$, we draw both endpoint indices independently and uniformly from $\{1,\ldots,N\}$.
For $\mathcal{E}_{\mathrm{patch}}$, we sample subsets of high-purity centers from several masks in one view, assigning centers to masks according to their dominant histogram entries.
Each subset contributes all distinct pairs among its centers, including both within-mask and cross-mask pairs.
We remove self-pairs and duplicate pairs from the combined pool.
The subset $\mathcal{E}_{\mathrm{obs}}\subseteq\mathcal{E}$ contains pairs jointly observed in at least one training view.

For mask $l$ in view $v$, we select a bounded subset $\mathcal{E}_{v,l}\subseteq\mathcal{E}_{\mathrm{obs}}$ of pairs incident to reconstruction centers associated with that mask.
We reserve proposals for both within-mask and cross-mask pairs and retain only those supported by at least two pose groups.
Their soft targets are supplied by the aggregated multiview statistics.
The view-mask pairs with nonempty proposal sets form
$\mathcal{M}=\{(v,l):|\mathcal{E}_{v,l}|>0\}$.

Each update draws 32,768 pairs, allocating half to each component of the sampling distribution
\begin{equation}
    p(i,j)=
    \frac{1}{2}p_{\mathrm{uniform}}(i,j)+
    \frac{1}{2}p_{\mathrm{mask}}(i,j).
    \label{eq:app_pair_sampling}
\end{equation}
Under $p_{\mathrm{uniform}}$, we sample a pair uniformly from $\mathcal{E}_{\mathrm{obs}}$.
Under $p_{\mathrm{mask}}$, we first sample $(v,l)$ uniformly from $\mathcal{M}$, then sample a pair uniformly from $\mathcal{E}_{v,l}$.
The second branch assigns equal sampling probability to each retained view-mask pair regardless of its image area or number of proposals.
The mixture therefore combines broad pair coverage with balanced sampling across masks.
Repeated draws retain their sampling multiplicity in the loss, although their field values are evaluated only once per update.

We additionally weight observations to reduce the contribution of centers incident to many candidate pairs.
Let $d_i$ count the distinct partners of center $i$ in $\mathcal{E}$, and define the inverse-degree factor $a_{ij}$ as
\begin{equation}
    d_i=\left|
        \{j:\{i,j\}\in\mathcal{E}\}
    \right|,\qquad
    a_{ij}=\frac{1}{\max(d_i,d_j)}.
    \label{eq:app_incident_weight}
\end{equation}
For a sampled pair multiset $\mathcal{B}$, the total weighted observation support in pose group $g$ is $Z_g$, and the groups with positive support form $\mathcal{G}_{\mathcal{B}}$:
\begin{equation}
    Z_g=\sum_{(i,j)\in\mathcal{B}}
    a_{ij}E_{ij}^{g},\qquad
    \mathcal{G}_{\mathcal{B}}=\{g:Z_g>0\}.
    \label{eq:app_group_exposure}
\end{equation}
The normalized observation weight for each sampled occurrence is
\begin{equation}
    W_{ij}^{g}=
    \frac{a_{ij}E_{ij}^{g}}
    {|\mathcal{G}_{\mathcal{B}}|Z_g},\qquad
    g\in\mathcal{G}_{\mathcal{B}}.
    \label{eq:app_observation_weight}
\end{equation}
This assigns equal total weight to each supported pose group while preserving relative observation support and inverse-degree weighting within the group.
Unsupported pair-group observations receive zero weight.

\paragraph{Mask-noise model.}
Same-mask agreement is an imperfect proxy for object co-membership: image masks may split one object into several regions or merge different objects.
We therefore model mask agreement as a noisy observation of the underlying co-membership relation.

For each pose group $g$, we learn $p_g^{\mathrm{same}}$, the probability of same-mask agreement between same-object locations, and $p_g^{\mathrm{diff}}$, the corresponding probability for different-object locations.
Allowing $p_g^{\mathrm{same}}<1$ accounts for mask splitting, while allowing $p_g^{\mathrm{diff}}>0$ accounts for mask merging.
The field can thus predict high co-membership despite imperfect mask agreement, or low co-membership despite occasional mask merging.
The probabilities are learned separately for each pose group to accommodate view-dependent mask errors.

For unconstrained scalars $a_g,b_g$, we use
\begin{equation}
\begin{aligned}
    p_g^{\mathrm{diff}}
    &=\epsilon_p+
    (1-\delta-2\epsilon_p)\,\sigma(b_g),\\
    p_g^{\mathrm{same}}
    &=p_g^{\mathrm{diff}}+\delta+
    (1-p_g^{\mathrm{diff}}-\delta-\epsilon_p)
    \,\sigma(a_g),
\end{aligned}
\label{eq:app_noise_parameterization}
\end{equation}
where $\epsilon_p=10^{-4}$ and $\delta=0.15$.
This enforces ordered probabilities with a minimum separation.
We initialize all groups at
$p_0^{\mathrm{same}}=0.85$ and
$p_0^{\mathrm{diff}}=0.15$.

For $R_{ij}=R(\boldsymbol{\mu}_i,\boldsymbol{\mu}_j)$, the predicted mask agreement is
\begin{equation}
    \widehat{u}_{ij}^{g}=
    p_g^{\mathrm{diff}}+
    (p_g^{\mathrm{same}}-p_g^{\mathrm{diff}})\,R_{ij}.
    \label{eq:app_expected_agreement}
\end{equation}
We regularize the learned probabilities toward their fixed initial values:
\begin{equation}
    \mathcal{L}_{\mathrm{noise}}=\frac{1}{G}\sum_{g=1}^{G}
    \left[
        D_{\mathrm{KL}}(
            p_0^{\mathrm{same}}\Vert\,p_g^{\mathrm{same}}
        )+
        D_{\mathrm{KL}}(
            p_0^{\mathrm{diff}}\Vert\,p_g^{\mathrm{diff}}
        )
    \right],
\label{eq:app_noise_regularization}
\end{equation}
where $G=8$ is the number of pose groups.
We use $\lambda_{\mathrm{noise}}=0.05$.

\paragraph{Consistency supervision.}
We select trusted pairs using agreement across multiple pose groups.
For each pair, define its supported groups as
\begin{equation}
    \mathcal{G}_{ij}=
    \{g:E_{ij}^{g}\geq10^{-6}\}.
    \label{eq:app_supported_groups}
\end{equation}
A pair is deemed trusted positive if
\begin{equation}
    |\mathcal{G}_{ij}|\geq2,
    \qquad
    \min_{g\in\mathcal{G}_{ij}}
        \bar{u}_{ij}^{g}\geq0.9,
    \label{eq:app_trusted_positive}
\end{equation}
with confidence
\begin{equation}
    \omega_{ij}=
    \frac{1}{|\mathcal{G}_{ij}|}
    \sum_{g\in\mathcal{G}_{ij}}
        |2\bar{u}_{ij}^{g}-1|.
    \label{eq:app_consistency_confidence}
\end{equation}
For the decoder's contradiction tests, we also identify trusted negative pairs satisfying
$|\mathcal{G}_{ij}|\geq2$ and
$\max_{g\in\mathcal{G}_{ij}}\bar{u}_{ij}^{g}\leq0.1$.
Observed pairs satisfying neither criterion remain eligible for the field loss $\mathcal{L}_{\mathrm{field}}$ with their original soft targets.

Each update samples 512 consistency triples.
For 256 triples, we draw a trusted-positive pair, choose one endpoint uniformly, and sample the third location from that endpoint's trusted-positive neighbors.
For the other 256 triples, we draw a trusted-positive pair with endpoint separation of at least $0.25$\,m and sample the third location uniformly from all reconstruction centers.
If no such distant pair exists, the second branch draws from the full trusted-positive pool.
The full and distant-positive pools are each capped at 200,000 pairs by uniform subsampling.

For the sampled triple set $\mathcal{T}$, we minimize
\begin{equation}
    \mathcal{L}_{\mathrm{cons}}=
    \frac{
        \sum_{(i,j,t)\in\mathcal{T}}
        \omega_{ij}
        \left[
            R(\boldsymbol{\mu}_i,\boldsymbol{\mu}_t)-
            R(\boldsymbol{\mu}_j,\boldsymbol{\mu}_t)
        \right]^2
    }{
        \sum_{(i,j,t)\in\mathcal{T}}\omega_{ij}
    }.
    \label{eq:app_consistency_loss}
\end{equation}
Both field predictions receive gradients.
The consistency weight follows
\begin{equation}
    \lambda_{\mathrm{cons}}(s)=
    0.1\,
    \operatorname{clip}
    \left(\frac{s-1000}{1000},0,1\right),
    \label{eq:app_consistency_schedule}
\end{equation}
where $s$ is the relation iteration.
Consistency starts after 1,000 iterations and reaches its full weight at iteration 2,000.
It encourages trusted-positive pairs to produce similar membership predictions for a shared third location.


\subsection{Optimization and Densification}
\label{app:optimization}
\label{app:basis_growth}

\begin{table*}[t]

\caption{
\textbf{Implementation settings shared across ScanNet++ and Replica.}
Iteration numbers refer to relation training unless otherwise specified.
}
\label{tab:app_implementation}

\centering
\small
\begin{tabular}{@{}p{0.32\textwidth}lp{0.32\textwidth}l@{}}
\toprule
Setting & Value & Setting & Value\\
\midrule
RGB iterations / relation iterations $T$
    & $30{,}000$ / $20{,}000$
    & Initial / maximum bases
    & $4{,}096$ / $16{,}384$\\
Adam learning rate $\eta_s$
    & $10^{-3}\rightarrow10^{-4}$
    & Gradient-norm limit
    & $1.0$\\
Initial / newborn marginal scale
    & $0.15$\,m / $0.075$\,m
    & Coupling bound $\|\mathbf{K}_m\|_2$
    & $0.99$\\
Logit truncation tolerance $\epsilon_{\ell}$
    & $10^{-3}$
    & Coordinate-query chunk size
    & $8{,}192$\\
Pairs per update $|\mathcal{B}|$
    & $32{,}768$
    & Mixture weights $(p_{\mathrm{uniform}},p_{\mathrm{mask}})$
    & $(0.5,0.5)$\\
Pose groups $G$
    & $8$
    & Noise reference rates $(p_0^{\mathrm{same}},p_0^{\mathrm{diff}})$
    & $(0.85,0.15)$\\
Minimum noise-rate separation $\delta$
    & $0.15$
    & Noise regularization weight $\lambda_{\mathrm{noise}}$
    & $0.05$\\
Trusted positive / negative thresholds on $\bar{u}_{ij}^{g}$
    & $0.9$ / $0.1$
    & Minimum supported groups $|\mathcal{G}_{ij}|$
    & $2$\\
Consistency triples per update $|\mathcal{T}|$
    & $512$
    & Full consistency weight $\lambda_{\mathrm{cons}}$
    & $0.1$\\
Consistency start / ramp length
    & $1{,}000$ / $1{,}000$
    & Distant-positive separation
    & $0.25$\,m\\
Densification/pruning interval
    & $500$
    & Densification start / end
    & $2{,}000$ / $15{,}000$\\
Densification candidate draws
    & $32{,}768$
    & Maximum additions per step
    & $512$\\
Pruning threshold on $|\beta_m|$
    & $0.005$
    & Minimum basis age
    & $1{,}000$\\
Pruning patience
    & $2$ checks
    & Maximum removal fraction
    & $5\%$\\
Pruning budget $\sum_{m\in\mathcal{D}}|\beta_m|$
    & $0.05$
    & Minimum retained bases
    & $4{,}096$\\
Reference candidate limit $|\mathcal{C}|$
    & $4{,}096$
    & Accepted proposal limit $|\mathcal{R}|$
    & $256$\\
Reference attempt limit $a$
    & $512$
    & Minimum newly covered points $|\mathcal{N}|$
    & $8$\\
Membership threshold $\tau$
    & $0.5$
    & Proposal-core threshold
    & $0.8$\\
Global merge probes
    & $8{,}192$
    & Additional probes per region
    & Up to $32$\\
Minimum shared core probes $n_{rs}^{\cap}$
    & $16$
    & Minimum overlap fraction $o_{rs}$
    & $0.3$\\
Minimum positive cross-region pairs $n_{rs}^{+}$
    & $4$
    & Maximum negative fraction $f_{rs}^{-}$
    & $0.05$\\
Observation-transfer radius
    & $0.05$\,m
    & Positive / negative pair cap
    & $200{,}000$ each\\
\bottomrule
\end{tabular}

\end{table*}

\paragraph{Optimization.}
We jointly optimize the relation-basis centers, covariance parameters, signed coefficients, global bias, and mask-noise parameters using Adam.
The learning rate decreases exponentially:
\begin{equation}
    \eta_s=
    \eta_{\mathrm{init}}
    \left(
        \frac{\eta_{\mathrm{final}}}
             {\eta_{\mathrm{init}}}
    \right)^{\frac{s-1}{T-1}},
    \label{eq:app_learning_rate}
\end{equation}
with $T=20{,}000$,
$\eta_{\mathrm{init}}=10^{-3}$, and
$\eta_{\mathrm{final}}=10^{-4}$.
We clip the global gradient norm to $1$.
The appearance reconstruction remains frozen throughout this stage.
Table~\ref{tab:app_implementation} summarizes the configuration.

\paragraph{Basis initialization.}
We initialize 4,096 bases from pairs drawn using the same mixture as the training sampler.
For an initialization pair $(i,j)$, we set
\begin{equation}
    \boldsymbol{\nu}_m^{A}=\boldsymbol{\mu}_i,
    \qquad
    \boldsymbol{\nu}_m^{B}=\boldsymbol{\mu}_j.
    \label{eq:app_basis_center_initialization}
\end{equation}
Both marginal covariances initially have principal standard deviations of $0.15$\,m.
The endpoint rotations are initialized to the identity.
The coupling rotations are initialized from normalized random quaternions, with normalized coupling values
$0.99\tanh(\boldsymbol{\rho}_m)=(0.025,0.05,0.1)$.

The initial coefficient reflects the aggregated mask agreement:
\begin{equation}
\begin{aligned}
    \bar{u}_{ij}
    &=\frac{\sum_g S_{ij}^{g}}{\sum_g E_{ij}^{g}},\\
    \beta_m
    &=0.2(\bar{u}_{ij}-0.5).
\end{aligned}
\label{eq:app_coefficient_initialization}
\end{equation}
We initialize the global bias to zero.
All endpoint centers subsequently move independently of the reconstruction centers.

\paragraph{Gradient-based densification.}
At each densification step, we draw 32,768 candidate pairs using the training sampler.
We evaluate each unique pair once while retaining its draw multiplicity in the candidate loss.
Candidates are ranked by the magnitude of the field-loss gradient with respect to their relation logits:
\begin{equation}
    s_{ij}=
    \left|
        \frac{\partial\mathcal{L}_{\mathrm{field}}}
             {\partial\ell(\boldsymbol{\mu}_i,\boldsymbol{\mu}_j)}
    \right|.
    \label{eq:app_growth_score}
\end{equation}
We discard self-pairs, zero-score candidates, and pairs already used to initialize a currently retained basis, treating reversed endpoint orders as the same pair.

We insert bases at up to 512 highest-scoring pairs per densification step, subject to the maximum capacity of 16,384 bases.
New bases are centered at the selected coordinate pairs, use marginal scales of $0.075$\,m, and start with $\beta_m=0$.
Their insertion therefore leaves the represented field unchanged before subsequent optimization.
Existing parameters and Adam moments are preserved; new parameter rows receive zero optimizer moments.

\paragraph{Pruning.}
Pruning is performed immediately before inserting new bases at each densification step.
A basis becomes eligible after it is at least 1,000 iterations old and satisfies
$|\beta_m|\leq0.005$ at two consecutive pruning checks.
A failed check resets its consecutive-check count.

We sort eligible bases by increasing $|\beta_m|$ and remove a prefix $\mathcal{D}$ subject to three limits:
no more than $5\%$ of the current bases are removed,
at least 4,096 bases remain, and
\begin{equation}
    \sum_{m\in\mathcal{D}}|\beta_m|
    \leq0.05.
    \label{eq:app_pruning_budget}
\end{equation}
Since each basis response lies in $[0,1]$, this budget limits the immediate change in any relation logit to $0.05$.
Retained bases preserve their optimizer state.
Pruning remains active when the basis count reaches its maximum, and new bases can refill the freed capacity in the same densification step.

Densification and pruning occur every 500 iterations from iteration 2,000 through 15,000.
The remaining 5,000 iterations refine the retained representation without further changes to its basis count.


\subsection{Instance Decoding}
\label{app:decoding}
\label{app:reference_selection}
\label{app:region_merging}

\begin{algorithm}[t]
\caption{Reference-query instance proposals}
\label{alg:app_reference_decoding}
\small
\begin{algorithmic}[1]
\Require Field $R$, locations $\mathcal{X}=\{\mathbf{x}_i\}_{i=1}^{N_{\mathcal{X}}}$,
    threshold $\tau=0.5$
\Ensure Initial labels $\tilde{k}_i$ and active references
\State Sample an ordered list $\mathcal{C}$ of up to $4{,}096$ candidate indices
\Statex \hspace{\algorithmicindent}uniformly without replacement from
    $\{1,\ldots,N_{\mathcal{X}}\}$
\State Mark all candidates untried
\State $b_i\gets0$ for all $i$ \Comment{highest retained proposal score}
\State $\tilde{k}_i\gets0$ for all $i$ \Comment{0 denotes unassigned}
\State $N_r\gets0$ \Comment{number of retained references}
\State $a\gets0$ \Comment{number of evaluated candidates}
\While{$N_r<256$ and $a<512$}
    \State $\mathcal{U}\gets
        \{j\in\mathcal{C}:j\text{ is untried},\;b_j<\tau\}$
    \Statex \hspace{\algorithmicindent}\Comment{eligible candidate indices}
    \If{$\mathcal{U}=\varnothing$}
        \State \textbf{break}
    \EndIf
    \State $j\gets\arg\min_{j\in\mathcal{U}}b_j$
    \Statex \hspace{\algorithmicindent}Resolve ties by the order in $\mathcal{C}$
    \State Mark $j$ tried; $a\gets a+1$
    \State $p_i\gets R(\mathbf{x}_j,\mathbf{x}_i)$ for all $i$
        \Comment{proposal scores}
    \State $\mathcal{N}\gets\{i:b_i<\tau,\;p_i\geq\tau\}$
    \Statex \hspace{\algorithmicindent}\Comment{newly covered location indices}
    \If{$|\mathcal{N}|\geq8$}
        \State $N_r\gets N_r+1$; $\mathbf{q}_{N_r}\gets\mathbf{x}_j$
        \ForAll{$i$ with $p_i>b_i$ and $p_i\geq\tau$}
            \State $\tilde{k}_i\gets N_r$
        \EndFor
        \State $b_i\gets\max(b_i,p_i)$ for all $i$
    \EndIf
\EndWhile
\State Remove empty regions and their references
\State Compact nonzero labels and reference indices together,
\Statex \hspace{\algorithmicindent}preserving reference acceptance order
\State $N_r\gets$ number of remaining references
\State \Return $\{\tilde{k}_i\}$ and $\{\mathbf{q}_r\}_{r=1}^{N_r}$
\end{algorithmic}
\end{algorithm}
\begin{algorithm}[t]
\caption{Complete-link merging of initial regions}
\label{alg:app_region_merging}
\small
\begin{algorithmic}[1]
\Require Initial labels $\tilde{k}_i$, compatibility indicators $A_{rs}$,
    overlap fractions $o_{rs}$
\Ensure Region-to-group map $\pi$ and final labels $\hat{k}_i$
\State $J\gets$ number of nonempty initial regions
\State $\mathcal{P}\gets\{\{1\},\ldots,\{J\}\}$
    \Comment{current groups of region indices}
\State $\mathcal{E}_{\mathrm{merge}}\gets
    \{(r,s):1\leq r<s\leq J,\;A_{rs}=1\}$
\Statex \hspace{\algorithmicindent}\Comment{compatible region pairs}
\State Sort $\mathcal{E}_{\mathrm{merge}}$ by decreasing $o_{rs}$
\Statex \hspace{\algorithmicindent}Resolve ties by increasing $(r,s)$
    in lexicographic order
\ForAll{$(r,s)\in\mathcal{E}_{\mathrm{merge}}$ in sorted order}
    \State Find $\mathcal{C}_r,\mathcal{C}_s\in\mathcal{P}$
    \Statex \hspace{\algorithmicindent}\Comment{groups containing $r$ and $s$, respectively}
    \If{$\mathcal{C}_r\neq\mathcal{C}_s$}
        \If{$A_{uv}=1$ for all
            $u\in\mathcal{C}_r,\;v\in\mathcal{C}_s$}
            \State Replace $\mathcal{C}_r$ and $\mathcal{C}_s$
                in $\mathcal{P}$ by their union
        \EndIf
    \EndIf
\EndFor
\State Order final groups by their smallest region index
\State $\pi(r)\gets$ index of the final group containing $r$
\State $\pi(0)\gets0$ \Comment{preserve unassigned locations}
\State $\hat{k}_i\gets\pi(\tilde{k}_i)$ for all $i$
\State \Return $\pi$ and $\{\hat{k}_i\}$
\end{algorithmic}
\end{algorithm}

We decode the field directly on scene coordinates
$\mathcal{X}=\{\mathbf{x}_i\}_{i=1}^{N_{\mathcal{X}}}$.
For benchmark evaluation, $\mathcal{X}$ contains the original annotated mesh vertices.
We restrict scoring to vertices with valid ground-truth annotations as described in Sec.~\ref{app:metrics}.
The decoder first generates membership proposals and assigns disjoint initial regions, then merges compatible regions.
The number of recovered instances is determined by the proposals and merging decisions.

\paragraph{Reference selection and proposal retention.}
We select reference points progressively so that their membership proposals extend coverage to previously uncovered scene locations.
Let $N_r$ be the number of reference points retained so far, and let $\mathbf{q}_r\in\mathcal{X}$ denote the $r$-th retained reference point.
For each location $\mathbf{x}_i$, we define its coverage score as
\begin{equation}
    b_i=\max_{r}R(\mathbf{q}_r,\mathbf{x}_i),
    \label{eq:app_best_membership}
\end{equation}
with $b_i=0$ when $N_r=0$.
A location is considered covered when $b_i\geq\tau$, where $\tau=0.5$.
From a uniformly sampled candidate pool, we repeatedly select the unevaluated, uncovered point with the lowest $b_i$.
We evaluate its membership proposal over $\mathcal{X}$ and retain it only if at least eight previously uncovered locations reach the threshold $\tau$.

Each location receives an initial label $\tilde{k}_i=\tilde{k}(\mathbf{x}_i)$ corresponding to its highest-scoring retained proposal, or label $0$ if no proposal reaches $\tau$.
This produces disjoint initial regions.
Algorithm~\ref{alg:app_reference_decoding} details the complete procedure.

\paragraph{Region compatibility and merging.}
We assess whether initial regions belong to the same object using proposal overlap and multiview mask agreement.
Let $\mathcal{S}_r=\{\mathbf{x}_i:\tilde{k}_i=r\}$ denote the nonempty region assigned to reference point $\mathbf{q}_r$.
We construct a shared probe set $\mathcal{Z}$ from up to 8,192 uniformly sampled locations in $\mathcal{X}$, up to 32 additional locations from each region, and one representative location per region, removing duplicates.
The per-region samples ensure coverage of small regions.
For each reference, we define its high-confidence proposal support as
\begin{equation}
    \mathcal{H}_r=
    \left\{
        \mathbf{z}\in\mathcal{Z}\colon
        R(\mathbf{q}_r,\mathbf{z})\geq0.8
    \right\}.
    \label{eq:app_proposal_core}
\end{equation}
We measure overlap by the shared-support count $n_{rs}^{\cap}$ and the fraction $o_{rs}$ of the smaller support shared by both proposals:
\begin{equation}
\begin{aligned}
    n_{rs}^{\cap}
    &=|\mathcal{H}_r\cap\mathcal{H}_s|,\\
    o_{rs}
    &=\frac{n_{rs}^{\cap}}
        {\max\left(1,\min(|\mathcal{H}_r|,|\mathcal{H}_s|)\right)}.
\end{aligned}
\label{eq:app_proposal_overlap}
\end{equation}
The supports $\mathcal{H}_r$ and $\mathcal{H}_s$ may overlap because they are evaluated on all probes, even though the assigned regions $\mathcal{S}_r$ and $\mathcal{S}_s$ are disjoint.

Multiview mask observations provide additional support or contradictions for merging.
We uniformly subsample up to 200,000 trusted pairs of each sign, using the definitions in Sec.~\ref{app:consistency}.
Since these pairs connect reconstruction centers, we associate each endpoint with its nearest location in $\mathcal{X}$ and use that location's initial region label.
We discard pairs if either association exceeds $0.05$\,m or has label $0$.
For distinct regions $r$ and $s$, let $n_{rs}^{+}$ and $n_{rs}^{-}$ count positive and negative pairs with one associated endpoint in each region.
The contradiction fraction is
\begin{equation}
    f_{rs}^{-}=
    \frac{n_{rs}^{-}}
    {\max(1,n_{rs}^{+}+n_{rs}^{-})}.
    \label{eq:app_contradiction_fraction}
\end{equation}
We define the compatibility indicator $A_{rs}\in\{0,1\}$ by
\begin{equation}
\begin{aligned}
    A_{rs}=1 \iff{}&
    (n_{rs}^{\cap}\geq16)\land(o_{rs}\geq0.3)\\
    &{}\land(n_{rs}^{+}\geq4)\land(f_{rs}^{-}\leq0.05).
\end{aligned}
\label{eq:app_region_compatibility}
\end{equation}

We merge groups using a complete-link rule: every pair of initial regions across the two groups must be compatible.
Compatibility remains fixed throughout merging, preventing a single compatible bridge from joining otherwise incompatible groups.
Algorithm~\ref{alg:app_region_merging} specifies the procedure and returns the map $\pi$ from initial regions to final groups.
The final assignment is $\hat{k}(\mathbf{x})=\pi(\tilde{k}(\mathbf{x}))$, with $\pi(0)=0$ preserving unassigned locations.
Once the references and $\pi$ are fixed, this assignment can be evaluated at arbitrary scene coordinates.

\section{Evaluation Details}
\label{app:evaluation}

\begin{table}[t]

\caption{
\textbf{The eight evaluated scenes from each dataset.}
}
\label{tab:app_scenes}

\centering
\small
\begin{tabular}{@{}ll@{}}
\toprule
ScanNet++ & Replica\\
\midrule
\texttt{8b5caf3398} & \texttt{office0}\\
\texttt{b20a261fdf} & \texttt{office1}\\
\texttt{66c98f4a9b} & \texttt{office2}\\
\texttt{88cf747085} & \texttt{office3}\\
\texttt{09c1414f1b} & \texttt{office4}\\
\texttt{9071e139d9} & \texttt{room0}\\
\texttt{a24f64f7fb} & \texttt{room1}\\
\texttt{c49a8c6cff} & \texttt{room2}\\
\bottomrule
\end{tabular}

\end{table}
\begin{table}[t]

\caption{
\textbf{Fixed vocabularies for open-vocabulary semantic segmentation.}
Predictions use all listed classes for each dataset.
Scene-level metrics average over classes present in the ground truth.
}
\label{tab:app_vocabularies}

\centering
\footnotesize
\setlength{\tabcolsep}{3pt}
\begin{tabular}{@{}lp{0.70\columnwidth}@{}}
\toprule
Dataset & Classes \\
\midrule
ScanNet++ (20) & wall, floor, door, table, cabinet, curtain, chair, bookshelf, window, whiteboard, monitor, sofa, bed, plant, tv, sink, counter, refrigerator, picture, stool \\
\addlinespace
Replica (21) & wall, floor, cabinet, bed, chair, sofa, table, door, window, bookshelf, picture, counter, desk, curtain, refrigerator, shower curtain, toilet, sink, bathtub, other, ceiling \\
\bottomrule
\end{tabular}

\end{table}


\subsection{Datasets and Metrics}
\label{app:datasets}
\label{app:metrics}

\paragraph{Datasets and preprocessing.}
We use ScanNet++ as our primary real-world benchmark because we evaluate instance recovery at annotated mesh vertices.
Small objects and fine boundaries can be difficult to resolve in ScanNet's RGB-D reconstructions.
The higher-resolution laser scans in ScanNet++ provide a more detailed geometric reference for evaluating these cases.
Replica complements ScanNet++ with rendered views of densely annotated indoor reconstructions.
Table~\ref{tab:app_scenes} lists the eight scenes from each dataset.

All methods use the same training views, camera calibration, and SAM ViT-H masks from the large-mask level of the LangSplat pipeline.
On ScanNet++, we use the selected training keyframes and resize the CoFields inputs to a maximum width of 1,600 pixels while preserving aspect ratio.
On Replica, we use every tenth RGB frame, yielding 200 views per scene at the native resolution of $1200\times680$.
We scale the camera intrinsics to each method's input resolution.
All Gaussian-based methods initialize from the original mesh vertex positions and colors.
MaskClustering uses depth rendered from an RGB reconstruction with the same initialization.
We use instance and semantic annotations only for evaluation.

\paragraph{Category-agnostic instance segmentation.}
We evaluate all nonempty ground-truth instances on the original mesh vertices with valid instance annotations, including instances of walls, floors, and ceilings.
On ScanNet++, we exclude anonymized vertices and assign each vertex with overlapping annotations to the smallest annotated object, breaking ties by annotation order.

Let $O_j^\star$ and $\widehat{O}_k$ denote the sets of evaluated vertices belonging to ground-truth instance $j$ and predicted instance $k$, respectively.
For each ground-truth instance, we compute its best IoU over all predictions in the scene,
\begin{equation}
    \operatorname{IoU}_j^{\max}=\max_k
    \frac{|O_j^\star \cap \widehat{O}_k|}
         {|O_j^\star \cup \widehat{O}_k|}.
    \label{eq:app_instance_matching}
\end{equation}
Matching is independent across ground-truth instances, so the same prediction may match more than one instance.
Vertices with valid ground-truth labels are included in the IoU computation even when they are unassigned in the prediction.
If no prediction overlaps $O_j^\star$, or if the scene has no predictions, we set $\operatorname{IoU}_j^{\max}=0$.

For a scene with $K_{\mathrm{gt}}$ ground-truth instances, we compute
\begin{equation}
\begin{aligned}
    \mathrm{mIoU}
    &= \frac{1}{K_{\mathrm{gt}}}
       \sum_{j=1}^{K_{\mathrm{gt}}} \operatorname{IoU}_j^{\max},\\
    \mathrm{mAcc}@t
    &= \frac{1}{K_{\mathrm{gt}}}
       \sum_{j=1}^{K_{\mathrm{gt}}}
       \mathbf{1}\!\left[\operatorname{IoU}_j^{\max}>t\right].
\end{aligned}
\label{eq:app_instance_metrics}
\end{equation}
Here, $\mathrm{mIoU}$ averages the best IoU across ground-truth instances, and $\mathrm{mAcc}@t$ gives the fraction whose best IoU strictly exceeds $t$, for $t\in\{0.25,0.50\}$.
We report each dataset metric as the average of its eight scene-level values.

\paragraph{Open-vocabulary semantic segmentation.}
Predictions use the full vocabulary listed in Table~\ref{tab:app_vocabularies}, with 20 classes for ScanNet++ and 21 for Replica.
On ScanNet++, we exclude anonymized vertices and map annotation names to the evaluation vocabulary.
We retain each remaining vertex covered by at least one annotation that maps to an evaluation class.
If several such annotations cover a vertex, we assign it the class of the smallest object among them, breaking ties by annotation order.

For each scene, let $\mathcal{C}_{\mathrm{gt}}$ denote the set of ground-truth classes present among the evaluated vertices.
For each $c\in\mathcal{C}_{\mathrm{gt}}$, let $\mathrm{TP}_c$, $\mathrm{FP}_c$, and $\mathrm{FN}_c$ denote the numbers of true-positive, false-positive, and false-negative vertices, respectively.
A vertex left unassigned in the prediction counts as a false negative for its ground-truth class.
We compute the scene-level metrics as
\begin{equation}
\begin{aligned}
    \mathrm{mIoU}
    &= \frac{1}{|\mathcal{C}_{\mathrm{gt}}|}
       \sum_{c\in\mathcal{C}_{\mathrm{gt}}}
       \frac{\mathrm{TP}_c}
            {\mathrm{TP}_c+\mathrm{FP}_c+\mathrm{FN}_c},\\
    \mathrm{mAcc}
    &= \frac{1}{|\mathcal{C}_{\mathrm{gt}}|}
       \sum_{c\in\mathcal{C}_{\mathrm{gt}}}
       \frac{\mathrm{TP}_c}
            {\mathrm{TP}_c+\mathrm{FN}_c}.
    \label{eq:app_semantic_metrics}
\end{aligned}
\end{equation}
Semantic $\mathrm{mIoU}$ and $\mathrm{mAcc}$ average class IoU and class recall, respectively, over the ground-truth classes present in each scene.
For each metric, we report the average of the eight scene scores in each dataset.


\subsection{Baseline Implementation Details}
\label{app:baselines}

We run the released implementations of all five baselines on the views and SAM masks described in Sec.~\ref{app:datasets}.
Below, we describe how we adapt these inputs for each baseline and obtain instance predictions at the evaluation vertices.
For open-vocabulary evaluation, we assign semantic labels to the resulting instances using the common procedure in Sec.~\ref{app:language}.

\paragraph{MaskClustering.}
We supply the shared SAM masks and depth maps rendered from the 30,000-iteration RGB reconstruction.
For pixels with accumulated opacity of at least $0.5$, we compute depth as the rendering-weighted mean of the camera-space depths.
We use the authors' ScanNet++ configuration for ScanNet++ and their ScanNet configuration for Replica.
We evaluate the resulting 3D proposals with overlaps intact.

\paragraph{GaussianGrouping.}
We use GaussianGrouping's DEVA tracker to assign consistent IDs to the shared SAM masks across views while preserving their original boundaries.
In each view, we match tracker outputs to SAM masks one-to-one by maximizing total IoU. Masks with positive-overlap matches inherit their track IDs, and unmatched masks receive new IDs.
For evaluation, each mesh vertex receives the predicted label of its nearest trained Gaussian center, with background predictions treated as unassigned.

\paragraph{SAGA.}
We train the RGB reconstruction for 30,000 iterations and the affinity features for 10,000 iterations.
For each shared SAM mask, we compute its 3D scale from rendered depth and camera intrinsics.
On ScanNet++, we sample 1,000 rays per update and smooth features over 16 neighboring Gaussians. On Replica, we use 1,600 rays and eight neighbors.
To obtain instances without user prompts, we run SAGA's released clustering procedure at a normalized scale of $0.5$ on both datasets.
Each evaluation vertex inherits the instance label of its nearest trained Gaussian center.

\paragraph{OpenGaussian.}
We use the released ScanNet training schedule on both datasets, with point positions fixed at the original mesh vertices and the shared SAM masks used for instance supervision.
We take each vertex's final two-level codebook assignment as its predicted instance label.

\paragraph{InstanceGaussian.}
We run the released ScanNet pipeline with anchor positions fixed at the original mesh vertices.
After instance extraction, graph merging, and smoothing, each evaluation vertex receives the label of its corresponding anchor.


\subsection{Open-Vocabulary Evaluation Protocols}
\label{app:language}
\label{app:language_protocol_comparison}
\label{app:feature_aggregation}

\begin{table*}[t]

\caption{
\textbf{Per-scene category-agnostic 3D instance segmentation on ScanNet++.}
Bold and underline indicate the best and second-best distinct scores in each column within a metric, including ties.
}
\label{tab:app_instance_scannetpp}

\centering
\small
\setlength{\tabcolsep}{1pt}
\begin{tabular*}{0.95\textwidth}{@{\extracolsep{\fill}}l*{9}{r}@{}}
\toprule
Method & \sceneid{8b5caf3398} & \sceneid{b20a261fdf} & \sceneid{66c98f4a9b} & \sceneid{88cf747085} & \sceneid{09c1414f1b} & \sceneid{9071e139d9} & \sceneid{a24f64f7fb} & \sceneid{c49a8c6cff} & Mean \\
\midrule
\multicolumn{10}{@{}l}{\textit{mIoU} (\%)} \\
MaskClustering & \underline{40.27} & \underline{48.20} & 39.28 & 34.28 & \textbf{23.11} & \underline{19.04} & 27.65 & \underline{38.09} & \underline{33.74} \\
GaussianGrouping & 17.38 & 13.42 & 14.10 & 18.56 & 8.75 & 8.14 & 21.70 & 13.13 & 14.40 \\
SAGA & 28.19 & 31.41 & 28.62 & 22.81 & 16.86 & 13.52 & 29.60 & 32.47 & 25.44 \\
OpenGaussian & 25.72 & 26.21 & 26.10 & 27.16 & 14.71 & 15.23 & 30.37 & 27.21 & 24.09 \\
InstanceGaussian & 35.86 & 42.33 & \underline{39.87} & \underline{37.53} & 17.74 & 17.56 & \underline{33.64} & 30.97 & 31.94 \\
CoFields & \textbf{49.08} & \textbf{50.15} & \textbf{45.98} & \textbf{40.06} & \underline{22.29} & \textbf{20.91} & \textbf{44.56} & \textbf{40.44} & \textbf{39.18} \\
\midrule
\multicolumn{10}{@{}l}{\textit{mAcc@0.25} (\%)} \\
MaskClustering & \underline{57.89} & \textbf{71.43} & \underline{65.12} & \underline{56.82} & \textbf{37.30} & \underline{30.11} & 44.00 & \underline{62.96} & \underline{53.20} \\
GaussianGrouping & 26.32 & 14.29 & 15.12 & 27.27 & 7.52 & 5.68 & 42.00 & 15.74 & 19.24 \\
SAGA & 43.86 & 46.94 & 51.16 & 36.36 & 24.14 & 18.75 & 40.00 & 61.11 & 40.29 \\
OpenGaussian & 45.61 & 40.82 & 46.51 & 43.18 & 21.32 & 22.73 & \underline{48.00} & 47.22 & 39.42 \\
InstanceGaussian & 56.14 & \underline{55.10} & 58.14 & 54.55 & 24.14 & 26.14 & 46.00 & 48.15 & 46.04 \\
CoFields & \textbf{73.68} & \textbf{71.43} & \textbf{75.58} & \textbf{63.64} & \underline{33.54} & \textbf{32.39} & \textbf{70.00} & \textbf{69.44} & \textbf{61.21} \\
\midrule
\multicolumn{10}{@{}l}{\textit{mAcc@0.50} (\%)} \\
MaskClustering & \underline{43.86} & \textbf{55.10} & \underline{38.37} & \underline{31.82} & \textbf{22.26} & \textbf{18.75} & 26.00 & \textbf{39.81} & \underline{34.50} \\
GaussianGrouping & 1.75 & 0.00 & 0.00 & 2.27 & 1.25 & 0.57 & 4.00 & 0.00 & 1.23 \\
SAGA & 19.30 & 30.61 & 18.60 & 9.09 & 12.23 & 9.09 & 28.00 & 24.07 & 18.87 \\
OpenGaussian & 12.28 & 12.24 & 5.81 & 13.64 & 2.82 & 5.68 & 20.00 & 12.96 & 10.68 \\
InstanceGaussian & 29.82 & 42.86 & 32.56 & \underline{31.82} & 11.91 & 11.36 & \underline{30.00} & 25.93 & 27.03 \\
CoFields & \textbf{49.12} & \underline{53.06} & \textbf{45.35} & \textbf{36.36} & \underline{15.99} & \underline{17.05} & \textbf{46.00} & \underline{35.19} & \textbf{37.26} \\
\bottomrule
\end{tabular*}

\end{table*}
\begin{table*}[t]

\caption{
\textbf{Per-scene category-agnostic 3D instance segmentation on Replica.}
Bold and underline indicate the best and second-best distinct scores in each column within a metric, including ties.
}
\label{tab:app_instance_replica}

\centering
\small
\setlength{\tabcolsep}{1pt}
\begin{tabular*}{0.95\textwidth}{@{\extracolsep{\fill}}l*{9}{r}@{}}
\toprule
Method & \sceneid{office0} & \sceneid{office1} & \sceneid{office2} & \sceneid{office3} & \sceneid{office4} & \sceneid{room0} & \sceneid{room1} & \sceneid{room2} & Mean \\
\midrule
\multicolumn{10}{@{}l}{\textit{mIoU} (\%)} \\
MaskClustering & 15.63 & 16.55 & \textbf{21.52} & \underline{16.83} & 18.90 & \textbf{32.73} & \textbf{33.28} & \underline{31.25} & \underline{23.34} \\
GaussianGrouping & 10.15 & 14.57 & 11.46 & 11.64 & 11.85 & 15.28 & 17.40 & 19.96 & 14.04 \\
SAGA & 14.51 & 13.71 & 13.95 & 15.66 & 10.62 & 21.89 & 25.57 & 23.84 & 17.47 \\
OpenGaussian & 10.79 & 15.18 & 16.48 & 14.44 & 16.25 & 23.50 & 25.49 & 22.82 & 18.12 \\
InstanceGaussian & \underline{21.03} & \textbf{28.99} & 10.43 & 14.93 & \underline{21.30} & 19.60 & 28.33 & 28.73 & 21.67 \\
CoFields & \textbf{24.29} & \underline{27.62} & \underline{20.44} & \textbf{20.86} & \textbf{24.66} & \underline{30.30} & \underline{32.88} & \textbf{34.86} & \textbf{26.99} \\
\midrule
\multicolumn{10}{@{}l}{\textit{mAcc@0.25} (\%)} \\
MaskClustering & 26.47 & 32.69 & \textbf{37.23} & \underline{27.43} & \underline{33.80} & \textbf{53.19} & \textbf{63.16} & \underline{52.46} & \underline{40.81} \\
GaussianGrouping & 17.65 & 21.15 & 18.09 & 18.58 & 12.68 & 25.53 & 24.56 & 34.43 & 21.58 \\
SAGA & 25.00 & 17.31 & 20.21 & \underline{27.43} & 14.08 & 31.91 & 40.35 & 39.34 & 26.96 \\
OpenGaussian & 11.76 & 23.08 & 22.34 & 23.01 & 26.76 & 42.55 & 47.37 & 36.07 & 29.12 \\
InstanceGaussian & \underline{32.35} & \underline{38.46} & 14.89 & 22.12 & \underline{33.80} & 31.91 & 42.11 & 44.26 & 32.49 \\
CoFields & \textbf{41.18} & \textbf{42.31} & \underline{31.91} & \textbf{34.51} & \textbf{43.66} & \underline{46.81} & \underline{57.89} & \textbf{60.66} & \textbf{44.87} \\
\midrule
\multicolumn{10}{@{}l}{\textit{mAcc@0.50} (\%)} \\
MaskClustering & \underline{16.18} & 9.62 & \textbf{17.02} & \underline{11.50} & 11.27 & \textbf{30.85} & \underline{24.56} & \underline{22.95} & \underline{17.99} \\
GaussianGrouping & 1.47 & 3.85 & 0.00 & 0.88 & 4.23 & 3.19 & 3.51 & 6.56 & 2.96 \\
SAGA & 5.88 & 5.77 & \underline{9.57} & 9.73 & 2.82 & 15.96 & 19.30 & 9.84 & 9.86 \\
OpenGaussian & 0.00 & 0.00 & 8.51 & 7.08 & 4.23 & 8.51 & 8.77 & 6.56 & 5.46 \\
InstanceGaussian & \underline{16.18} & \textbf{28.85} & 6.38 & 8.85 & \underline{12.68} & 12.77 & 21.05 & \underline{22.95} & 16.21 \\
CoFields & \textbf{20.59} & \underline{21.15} & \textbf{17.02} & \textbf{18.58} & \textbf{14.08} & \underline{26.60} & \textbf{33.33} & \textbf{29.51} & \textbf{22.61} \\
\bottomrule
\end{tabular*}

\vskip 0.1in
\end{table*}
\begin{table*}[t]

\caption{
\textbf{Per-scene open-vocabulary semantic segmentation on ScanNet++.}
We use the shared language protocol of Table~\ref{tab:open_vocab} and give equal weight to each scene in the mean.
Bold and underline indicate the best and second-best distinct scores in each column within a metric, including ties.
}
\label{tab:app_semantic_scannetpp}

\centering
\small
\setlength{\tabcolsep}{1pt}
\begin{tabular*}{0.95\textwidth}{@{\extracolsep{\fill}}l*{9}{r}@{}}
\toprule
Method & \sceneid{8b5caf3398} & \sceneid{b20a261fdf} & \sceneid{66c98f4a9b} & \sceneid{88cf747085} & \sceneid{09c1414f1b} & \sceneid{9071e139d9} & \sceneid{a24f64f7fb} & \sceneid{c49a8c6cff} & Mean \\
\midrule
\multicolumn{10}{@{}l}{\textit{mIoU} (\%)} \\
MaskClustering & 16.32 & 37.68 & 0.00 & 15.17 & 19.98 & 11.48 & 22.35 & 31.09 & 19.26 \\
GaussianGrouping & 15.50 & 9.58 & 4.54 & 13.98 & 11.52 & 15.26 & 15.22 & 7.23 & 11.61 \\
SAGA & \underline{40.15} & \textbf{48.15} & 54.71 & 33.70 & \textbf{42.13} & \underline{50.45} & \textbf{60.08} & \underline{53.06} & \underline{47.80} \\
OpenGaussian & 22.23 & 28.50 & 26.77 & 10.89 & 16.56 & 20.62 & 11.78 & 3.45 & 17.60 \\
InstanceGaussian & 22.23 & 31.55 & \textbf{84.34} & \textbf{50.61} & \underline{40.62} & 50.39 & \underline{56.11} & 36.90 & 46.60 \\
CoFields & \textbf{45.46} & \underline{41.89} & \underline{73.09} & \underline{46.22} & 31.87 & \textbf{50.98} & 47.01 & \textbf{54.67} & \textbf{48.90} \\
\midrule
\multicolumn{10}{@{}l}{\textit{mAcc} (\%)} \\
MaskClustering & 18.38 & 44.80 & 0.00 & 25.87 & 22.58 & 11.99 & 24.64 & 32.16 & 22.55 \\
GaussianGrouping & 20.10 & 12.61 & 4.58 & 14.47 & 12.92 & 19.71 & 20.57 & 7.56 & 14.06 \\
SAGA & \underline{57.06} & \textbf{60.88} & 59.31 & 65.90 & \textbf{57.48} & \underline{66.77} & \textbf{71.36} & \textbf{60.68} & \underline{62.43} \\
OpenGaussian & 28.44 & 33.33 & 27.04 & 23.65 & 20.20 & 35.95 & 12.25 & 3.76 & 23.08 \\
InstanceGaussian & 45.07 & \underline{52.65} & \textbf{88.69} & \textbf{70.95} & \underline{55.35} & 58.68 & \underline{68.17} & 47.63 & 60.90 \\
CoFields & \textbf{78.44} & 52.30 & \underline{76.11} & \underline{66.24} & 43.70 & \textbf{73.04} & 50.58 & \underline{59.59} & \textbf{62.50} \\
\bottomrule
\end{tabular*}

\end{table*}
\begin{table*}[t]

\caption{
\textbf{Per-scene open-vocabulary semantic segmentation on Replica.}
We use the shared language protocol of Table~\ref{tab:open_vocab} and give equal weight to each scene in the mean.
Bold and underline indicate the best and second-best distinct scores in each column within a metric, including ties.
}
\label{tab:app_semantic_replica}

\centering
\small
\setlength{\tabcolsep}{1pt}
\begin{tabular*}{0.95\textwidth}{@{\extracolsep{\fill}}l*{9}{r}@{}}
\toprule
Method & \sceneid{office0} & \sceneid{office1} & \sceneid{office2} & \sceneid{office3} & \sceneid{office4} & \sceneid{room0} & \sceneid{room1} & \sceneid{room2} & Mean \\
\midrule
\multicolumn{10}{@{}l}{\textit{mIoU} (\%)} \\
MaskClustering & 13.17 & 0.38 & 25.43 & 20.76 & 4.44 & 36.04 & 20.17 & \underline{45.70} & 20.76 \\
GaussianGrouping & 21.15 & \underline{9.59} & 20.65 & 19.58 & 19.68 & 32.66 & 21.59 & 32.37 & 22.16 \\
SAGA & 35.64 & 5.64 & \underline{41.20} & \underline{41.29} & 12.85 & \textbf{53.79} & 44.10 & 41.97 & 34.56 \\
OpenGaussian & 6.14 & 1.30 & 27.00 & 24.27 & 17.59 & 35.10 & 29.86 & 19.26 & 20.06 \\
InstanceGaussian & \textbf{46.07} & \textbf{16.37} & 36.89 & \textbf{43.44} & \underline{26.25} & 35.37 & \underline{44.38} & 36.80 & \underline{35.70} \\
CoFields & \underline{45.11} & 7.82 & \textbf{42.45} & 37.29 & \textbf{35.60} & \underline{52.21} & \textbf{54.50} & \textbf{49.42} & \textbf{40.55} \\
\midrule
\multicolumn{10}{@{}l}{\textit{mAcc} (\%)} \\
MaskClustering & 16.02 & 0.43 & 29.04 & 21.61 & 4.70 & 41.10 & 21.78 & 54.99 & 23.71 \\
GaussianGrouping & 24.28 & 11.49 & 24.99 & 21.08 & 21.04 & 39.79 & 25.23 & 40.52 & 26.05 \\
SAGA & 52.54 & \underline{11.64} & \textbf{52.25} & \textbf{56.62} & 16.68 & \textbf{67.46} & \underline{58.57} & \underline{58.25} & \underline{46.75} \\
OpenGaussian & 7.01 & 1.48 & 31.67 & 29.61 & 23.99 & 39.08 & 37.31 & 27.35 & 24.69 \\
InstanceGaussian & \textbf{63.07} & \textbf{23.31} & 43.56 & \underline{52.81} & \underline{36.34} & 48.09 & 56.81 & 49.14 & 46.64 \\
CoFields & \underline{55.66} & 10.69 & \underline{49.54} & 49.29 & \textbf{45.48} & \underline{61.21} & \textbf{63.95} & \textbf{65.25} & \textbf{50.13} \\
\bottomrule
\end{tabular*}

\end{table*}

Open-vocabulary segmentation scores depend on both the recovered 3D instances and the language features used to label them.
To compare instance predictions under the same conditions, we use a common feature extractor and the same procedure for assigning semantic labels to every method in Table~\ref{tab:open_vocab}.
For the supplementary comparison in Table~\ref{tab:app_open_vocab_baselines}, we use each baseline's own language pipeline on the same scenes and evaluation vertices.

\paragraph{Language feature extraction.}
For each training view, we generate 2D mask proposals with FastSAM-x and extract one 768-dimensional feature per proposal using frozen Mask-Adapter with a ConvNeXt-L CLIP backbone.
We compute these proposal features once per scene and reuse them across all methods.
We use the FastSAM proposals for semantic labeling and the SAM ViT-H masks described in Sec.~\ref{app:datasets} for instance recovery.
For each class in the dataset vocabulary, we encode the prompt \texttt{a \{class\} in a photo.} with the corresponding text encoder.

\paragraph{Multiview aggregation and prediction.}
In each training view, we match the visible regions of predicted 3D instances to 2D proposals by overlap.
A proposal matched to one instance provides a direct observation.
Two instances can each use the same proposal as a shared observation if they also appear together in matched proposals from other views.
If a direct feature is available, we retain only shared observations whose features agree with it.
We aggregate direct and shared observations separately over at most eight views each, weighting observations by proposal quality and overlap.
When both features are available, we average their normalized vectors.
Each instance receives the class whose text feature has the highest cosine similarity to its aggregated feature.
For vertices covered by overlapping MaskClustering proposals, we use the class of the proposal with the highest such similarity.
Vertices without a supported prediction remain unassigned.

\section{Additional Quantitative Results}
\label{app:additional_results}

\begin{table*}[t]

\caption{
\textbf{Open-vocabulary segmentation baselines.}
We compare the shared language pipeline from Table~\ref{tab:open_vocab} with each baseline's own pipeline and report the mean over eight scenes per dataset.
$\Delta$ gives the baseline-specific score minus the shared score in percentage points.
Bold and underline mark the best and second-best scores across both pipelines for each dataset and metric.
CoFields is shown as a reference under the shared pipeline.
}
\label{tab:app_open_vocab_baselines}

\centering
\small
\begin{tabular}{l rrr rrr}
\toprule
& \multicolumn{3}{c}{mIoU (\%)}
& \multicolumn{3}{c}{mAcc (\%)} \\
\cmidrule(lr){2-4}\cmidrule(lr){5-7}
Method & Shared & Baseline-specific & $\Delta$
       & Shared & Baseline-specific & $\Delta$ \\
\midrule
\multicolumn{7}{l}{\textit{ScanNet++}} \\
MaskClustering   & 19.26 & 24.58 & $+5.32$  & 22.55 & 30.78 & $+8.23$  \\
GaussianGrouping & 11.61 &  8.02 & $-3.59$  & 14.06 &  8.58 & $-5.48$  \\
SAGA             & \underline{47.80} & 1.50 & $-46.30$ & \underline{62.43} & 1.51 & $-60.92$ \\
OpenGaussian     & 17.60 & 31.20 & $+13.60$ & 23.08 & 44.14 & $+21.06$ \\
InstanceGaussian & 46.60 & 29.69 & $-16.91$ & 60.90 & 43.01 & $-17.89$ \\
CoFields         & \textbf{48.90} & -- & -- & \textbf{62.50} & -- & -- \\
\midrule
\multicolumn{7}{l}{\textit{Replica}} \\
MaskClustering   & 20.76 & 27.95 & $+7.19$  & 23.71 & 33.57 & $+9.86$  \\
GaussianGrouping & 22.16 & 11.58 & $-10.58$ & 26.05 & 12.43 & $-13.62$ \\
SAGA             & 34.56 &  2.72 & $-31.84$ & \underline{46.75} & 2.97 & $-43.78$ \\
OpenGaussian     & 20.06 & 22.70 & $+2.64$  & 24.69 & 31.56 & $+6.87$  \\
InstanceGaussian & \underline{35.70} & 28.88 & $-6.82$ & 46.64 & 40.41 & $-6.23$ \\
CoFields         & \textbf{40.55} & -- & -- & \textbf{50.13} & -- & -- \\
\bottomrule
\end{tabular}

\end{table*}
\begin{table}[t]
\centering
\caption{\textbf{Effect of basis capacity on ScanNet++ instance segmentation.}
Scores are averaged over eight scenes.}
\label{tab:app_basis_capacity}
\small
\setlength{\tabcolsep}{5pt}
\begin{tabular}{rrrr}
\toprule
& \multicolumn{3}{c}{Instance segmentation (\%)} \\
\cmidrule(lr){2-4}
Basis cap & mIoU & mAcc@0.25 & mAcc@0.50 \\
\midrule
 4,096 & 37.72 & 59.24 & 32.60 \\
 8,192 & 38.55 & \textbf{62.08} & 36.12 \\
16,384 & \textbf{39.18} & 61.21 & \textbf{37.26} \\
32,768 & 39.11 & 60.11 & 36.85 \\
65,536 & 38.72 & 60.53 & 34.54 \\
\bottomrule
\end{tabular}
\end{table}
\begin{figure}[t]
\centering
\includegraphics[width=\linewidth]{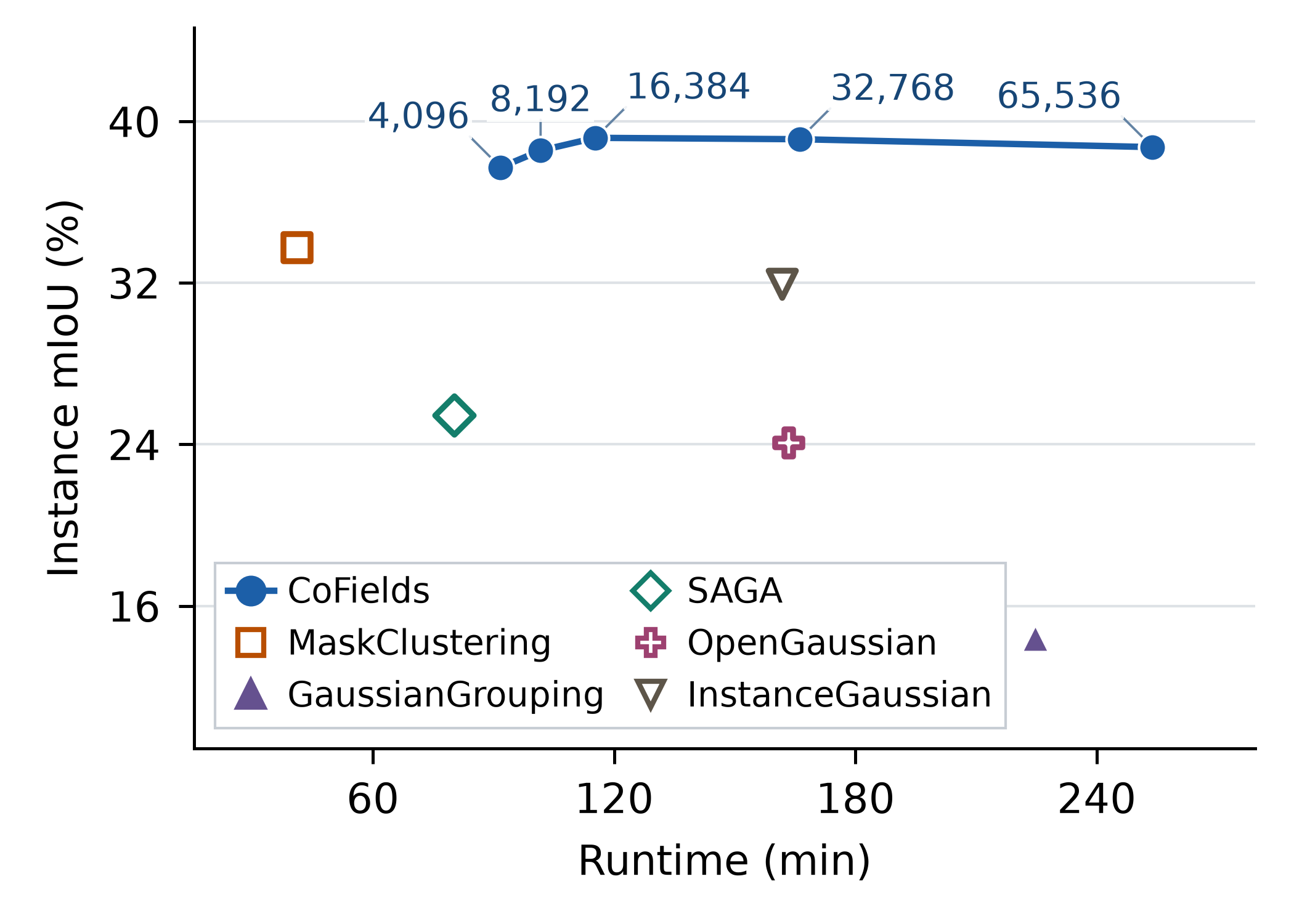}

\caption{
\textbf{Runtime and instance segmentation accuracy on ScanNet++.}
The blue line connects the five CoFields settings, labeled by basis cap.
Hollow markers indicate that runtime was estimated from logs or file timestamps for at least one scene.
}

\label{fig:app_capacity_efficiency}
\end{figure}

\begin{figure*}[t]
\centering
\includegraphics[width=\textwidth]{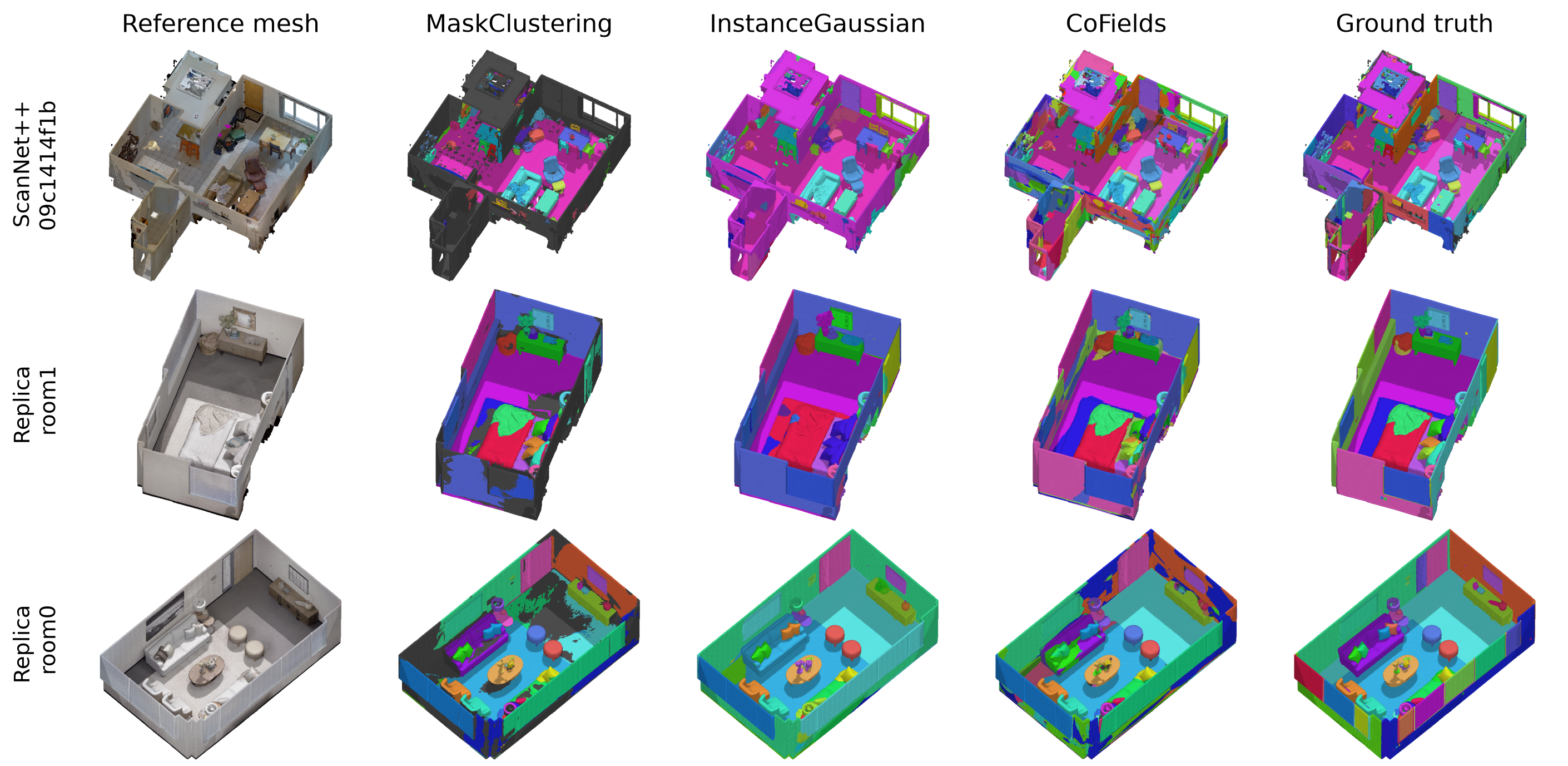}

\caption{
\textbf{Category-agnostic 3D instance segmentation on ScanNet++ and Replica.}
For each method, we match predicted instances to ground-truth instances by overlap in the displayed view and use the same color for each matched pair.
}

\label{fig:app_instances}
\end{figure*}
\begin{figure*}[t]
\centering
\includegraphics[width=\textwidth]{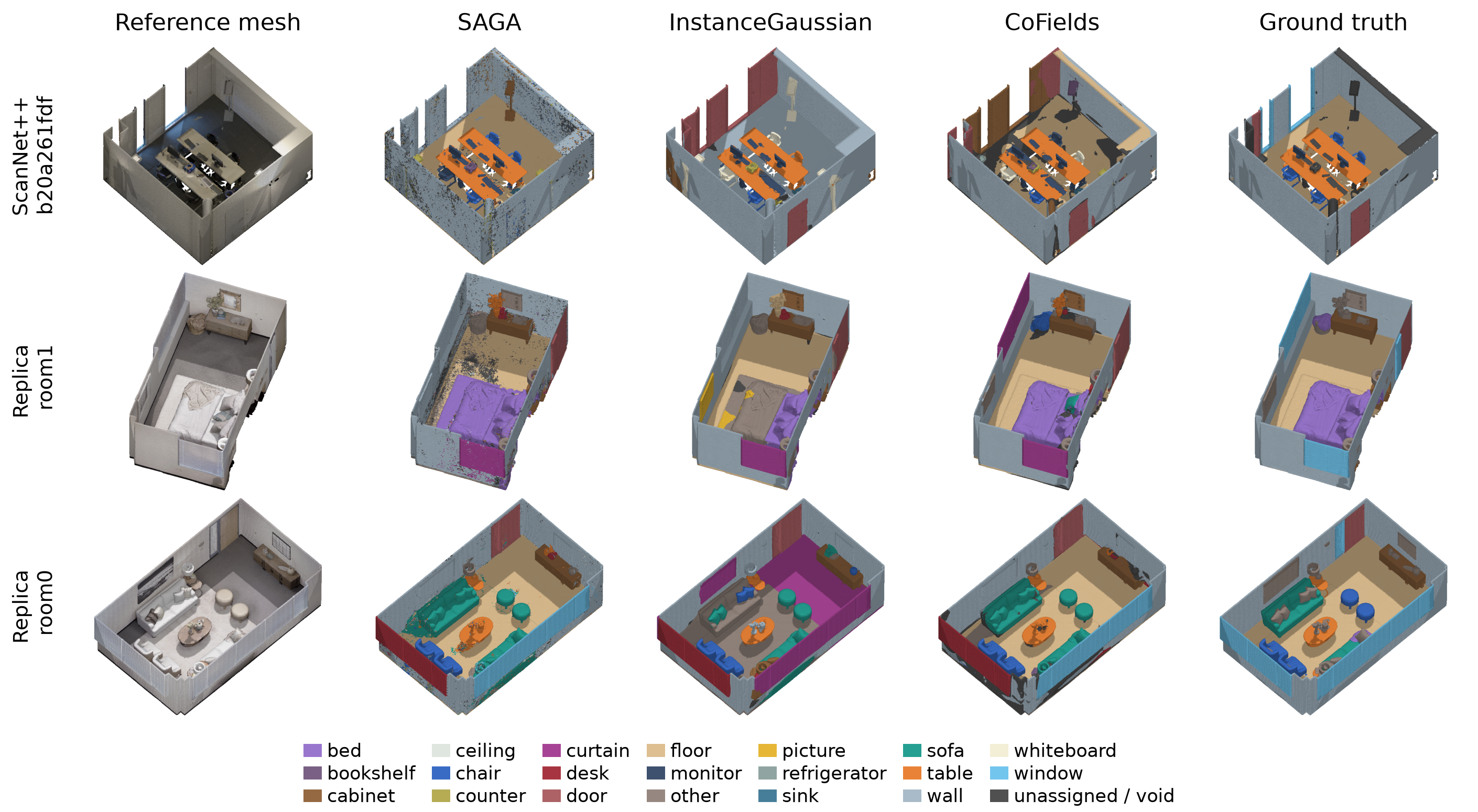}

\caption{
\textbf{Open-vocabulary 3D semantic segmentation on ScanNet++ and Replica.}
All methods use the shared language protocol from Sec.~\ref{app:language}.
Colors indicate semantic classes, and dark gray marks unassigned predictions or vertices without a ground-truth class in the evaluation vocabulary.
}

\label{fig:app_semantics}
\vskip 0.1in
\end{figure*}
\begin{figure*}[t]
\centering
\includegraphics[width=0.88\textwidth]{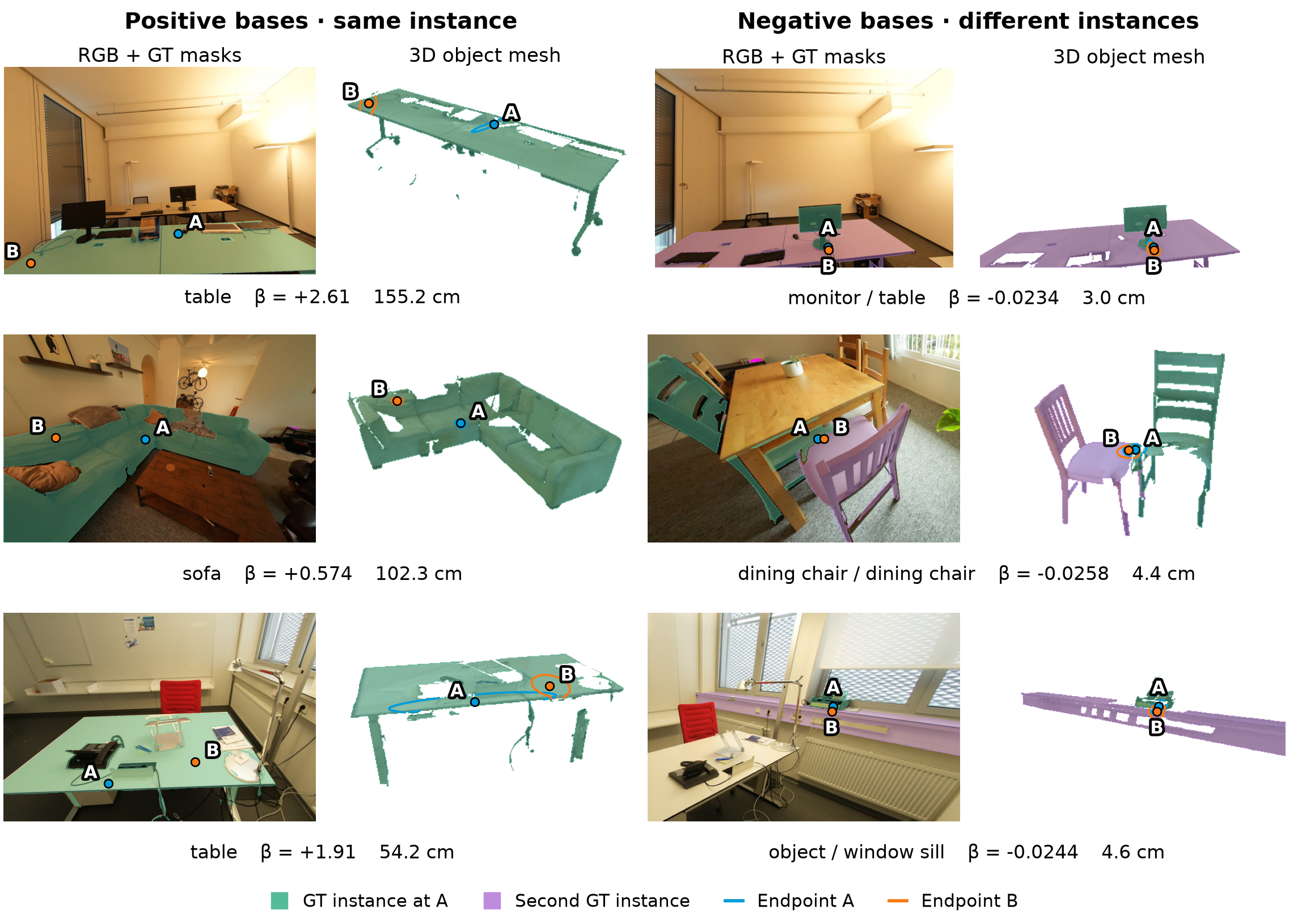}

\caption{
\textbf{Learned relation bases on ScanNet++.}
We select positive bases ($\beta>0$) with endpoints near different parts of the same instance and negative bases ($\beta<0$) with endpoints near two distinct instances in close proximity.
Each example shows an RGB view and the corresponding 3D mesh, with matching colors for the ground-truth instances.
A and B mark the learned endpoint centers, and the distance below each example gives their 3D separation.
Blue and orange contours show where the one-standard-deviation ellipsoids of the two endpoint marginals intersect the visible mesh.
}

\label{fig:app_basis_neighborhoods}
\end{figure*}


\subsection{Per-Scene Results}
\label{app:instance_results}
\label{app:semantic_results}

\paragraph{Category-agnostic instance segmentation.}
Tables~\ref{tab:app_instance_scannetpp} and~\ref{tab:app_instance_replica} give the per-scene results for Table~\ref{tab:instance_segmentation}.
CoFields achieves the highest instance mIoU on seven of eight ScanNet++ scenes and four of eight Replica scenes and ranks second on the remaining five scenes.
Its largest lead is on ScanNet++ scene \texttt{a24f64f7fb}, with 44.56\% mIoU compared with 33.64\% for InstanceGaussian.
On Replica, MaskClustering leads on \texttt{office2}, \texttt{room0}, and \texttt{room1}, while InstanceGaussian leads on \texttt{office1}.

\paragraph{Open-vocabulary semantic segmentation.}
Tables~\ref{tab:app_semantic_scannetpp} and~\ref{tab:app_semantic_replica} give the per-scene results for Table~\ref{tab:open_vocab}.
Under the shared language protocol, CoFields has the highest mean semantic mIoU on both datasets.
It ranks first on three of eight ScanNet++ scenes and four of eight Replica scenes.
Its largest lead on Replica is on \texttt{room1}, with 54.50\% mIoU compared with 44.38\% for InstanceGaussian.

\paragraph{Baseline-specific language pipelines.}
Table~\ref{tab:app_open_vocab_baselines} compares the shared language pipeline with each baseline's own pipeline.
On ScanNet++, SAGA reaches 47.80\% mIoU with the shared pipeline and 1.50\% with its own.
To obtain dense predictions from SAGA's class queries, we use the first accepted mask for each class as its exemplar.
For each Gaussian, we select the class whose exemplar has the highest cosine similarity to its affinity feature and leave the Gaussian unassigned if the score is at most $0.85$.
With this rule, SAGA leaves 86.95\% of evaluated vertices unassigned on ScanNet++ and 83.71\% on Replica, compared with 6.77\% and 12.33\%, respectively, under the shared pipeline.

InstanceGaussian also scores higher with the shared pipeline on Replica, reaching 35.70\% mIoU compared with 28.88\% with its own pipeline.
MaskClustering and OpenGaussian achieve higher mIoU with their own pipelines on both datasets.
We use the shared pipeline in Table~\ref{tab:open_vocab} to compare the recovered instances using the same language features and labeling procedure.


\subsection{Additional Ablations}
\label{app:ablations}

\paragraph{Basis capacity.}
Table~\ref{tab:app_basis_capacity} compares five basis caps on the eight ScanNet++ scenes.
All runs start with 4,096 bases and finish at their respective caps.
We vary the cap from 4,096 to 65,536 in powers of two and use the main-paper results for the default cap of 16,384.
The 4,096-basis setting keeps the basis count fixed throughout training.

For the larger caps, we schedule 27 densification steps, one every 500 relation-training steps from step 2,000 through step 15,000.
At caps of 8,192, 16,384, 32,768, and 65,536, we allow up to 256, 512, 2,048, and 4,096 new bases per densification step, respectively.
Instance mIoU increases from 37.72\% at 4,096 bases to 39.18\% at the default cap.
The two larger caps yield similar mIoU, at 39.11\% and 38.72\%, respectively.


\subsection{Runtime and Accuracy}
\label{app:efficiency}

Figure~\ref{fig:app_capacity_efficiency} compares runtime and instance mIoU across methods, averaged over the eight ScanNet++ scenes.
Runtime includes training or clustering, instance decoding, and any required RGB reconstruction.
Increasing the CoFields basis cap from 4,096 to 16,384 raises instance mIoU from 37.72\% to 39.18\% and increases mean runtime from 92 to 115 minutes per scene.
Both larger caps take longer and yield slightly lower mIoU than the default cap of 16,384.

\section{Additional Visualizations}
\label{app:visualizations}


\subsection{Instance and Semantic Segmentation}
\label{app:qualitative_results}

Figures~\ref{fig:app_instances} and~\ref{fig:app_semantics} show instance and semantic segmentation results on ScanNet++ and Replica.
In Replica \texttt{room0}, CoFields separates the two round seats beside the coffee table, while InstanceGaussian groups them into one instance.
In ScanNet++ scene \texttt{b20a261fdf}, CoFields correctly labels most of the floor around the tables, while InstanceGaussian labels much of it as wall.


\subsection{Learned Bases and Membership Queries}
\label{app:basis_analysis}
\label{app:basis_visualization}

\paragraph{Learned bases.}
For each basis, we measure the distance $d$ between its learned endpoint centers and the geometric mean of the six principal standard deviations of its two endpoint marginals.
We normalize both quantities by the diagonal of the bounding box of the reconstruction Gaussian centers.
We also report the relative separation $d/(s_A+s_B)$, where $s_A$ and $s_B$ are the marginal standard deviations along the line joining the centers.
To measure movement during training, we match the final centers to their initial positions in the order that minimizes their root-mean-square displacement.
Averaged over the eight ScanNet++ scenes, the per-scene median displacement is 1.08\% of the scene diagonal for positive bases and 0.68\% for negative bases.
Figure~\ref{fig:app_basis_neighborhoods} shows three positive and three negative bases after training.
One positive basis spans 155.2\,cm across a table, and one negative basis has endpoints 4.4\,cm apart on two different chairs.

\begin{figure*}[t]
\centering
\begin{minipage}[t]{0.495\textwidth}
\centering
\includegraphics[width=\linewidth]{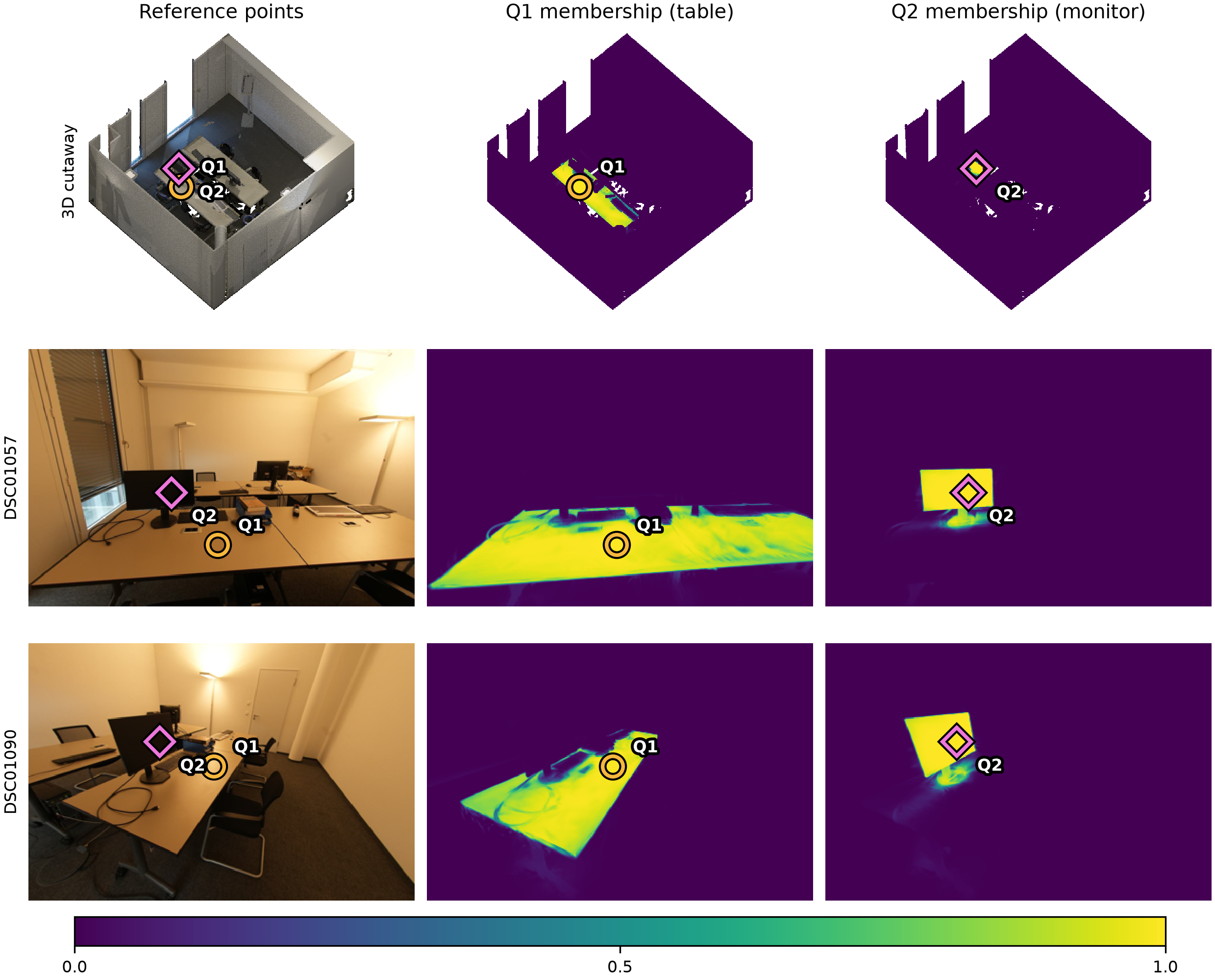}
\par\smallskip
{\small (a) ScanNet++ \texttt{b20a261fdf}}
\end{minipage}\hfill
\begin{minipage}[t]{0.495\textwidth}
\centering
\includegraphics[width=\linewidth]{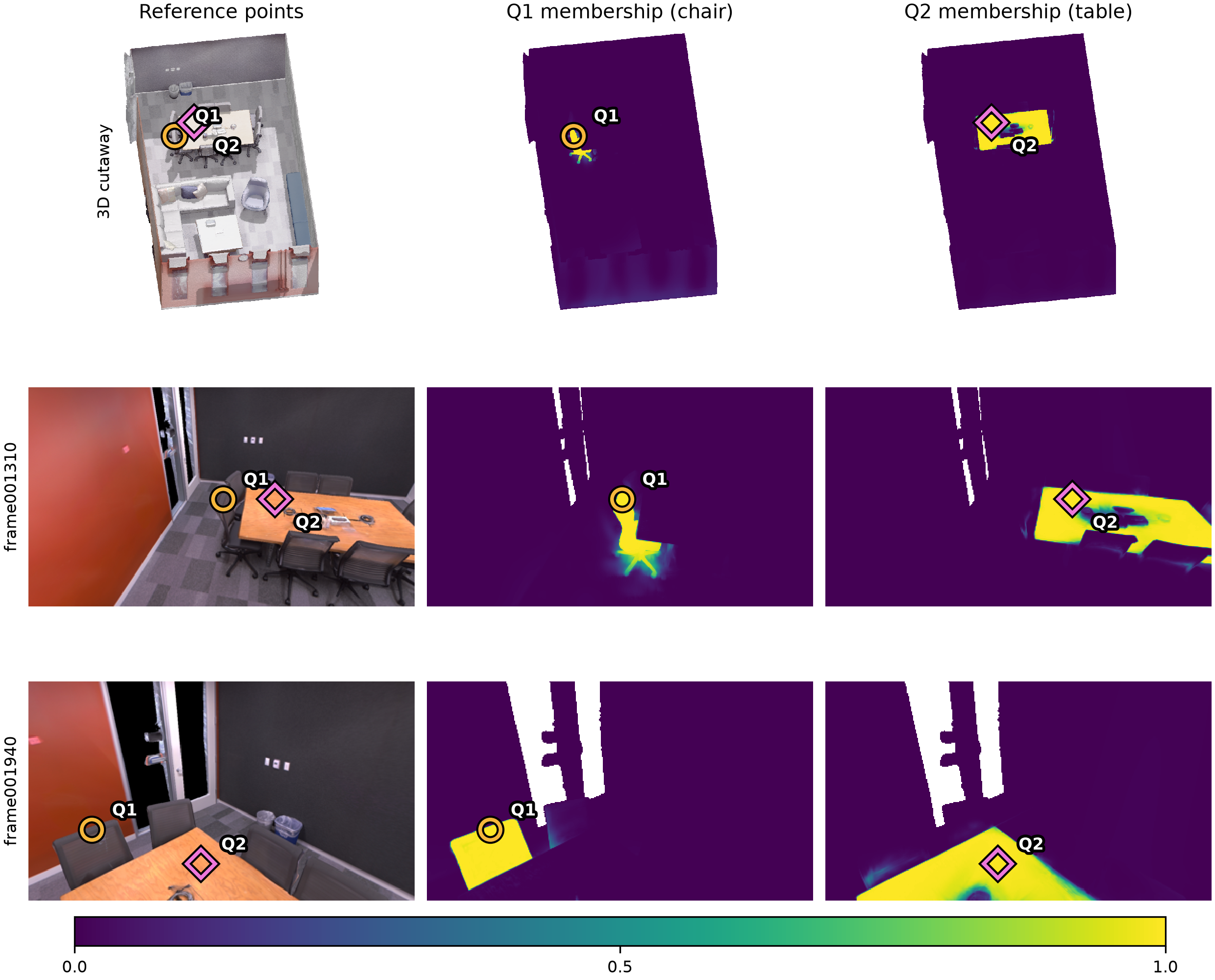}
\par\smallskip
{\small (b) Replica \texttt{office3}}
\end{minipage}

\caption{
\textbf{Co-membership queries across views.}
The circle and diamond mark the same two 3D reference points in the scene overview and both camera views.
Each heatmap shows the response to one reference point, with yellow indicating higher co-membership.
In (a), the two queries select the tabletop and the monitor resting on it.
In (b), the chair query highlights one of the chairs around the table, while the table query highlights the tabletop.
}

\label{fig:app_object_queries}
\end{figure*}

\paragraph{Membership queries.}
Figure~\ref{fig:app_object_queries} shows how the co-membership field responds to reference points on neighboring objects.
We evaluate each query at mesh vertices for the 3D view and render the scores at reconstruction Gaussian centers into two training views where both reference points are visible.
In ScanNet++ scene \texttt{b20a261fdf}, moving the reference point from the tabletop to the monitor shifts the strongest response to the monitor in both views.
In Replica \texttt{office3}, the chair query highlights one chair among several around the table, while the table query highlights the tabletop.


\subsection{Failure Cases and Limitations}
\label{app:failure_cases}
\label{app:limitations}

\begin{figure*}[t]
\centering
\includegraphics[width=\textwidth]{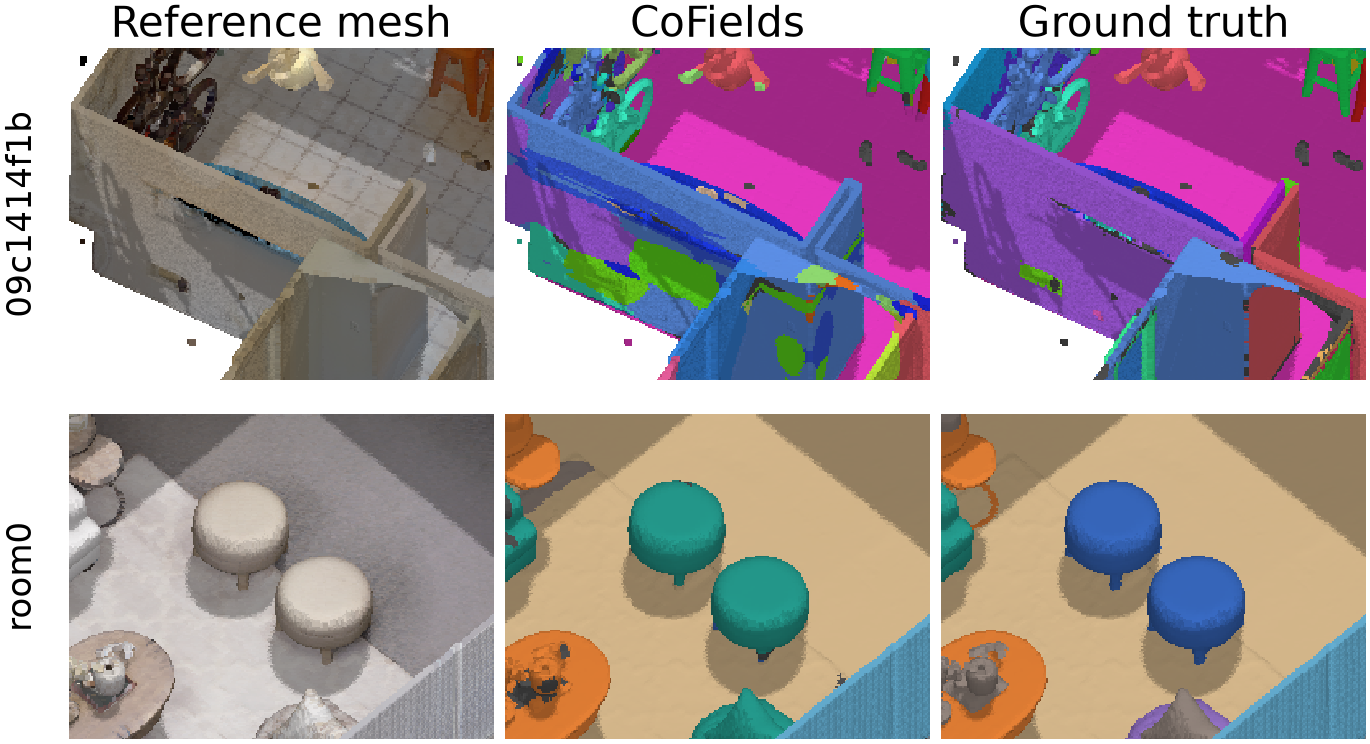}

\caption{
\textbf{Instance and semantic segmentation failures.}
In ScanNet++ scene \texttt{09c1414f1b} (top), CoFields assigns several instance labels to a single annotated wall.
In Replica \texttt{room0} (bottom), the shared language pipeline labels both round seats as sofas (teal), while the ground truth labels them as chairs (blue).
}

\label{fig:app_failure_cases}
\end{figure*}

CoFields can split large surfaces into several instances, as shown by the wall in ScanNet++ scene \texttt{09c1414f1b} (Fig.~\ref{fig:app_failure_cases}, top).
Walls, floors, and ceilings often extend beyond a single camera view, so distant parts of the same surface may rarely appear together in a 2D mask.
This provides little direct supervision that those parts belong to the same instance and may lead to fragmentation.
In Replica \texttt{room0}, CoFields separates the two round seats, but the shared language pipeline labels both as sofas even though they are annotated as chairs (Fig.~\ref{fig:app_failure_cases}, bottom).



\end{document}